\documentclass[journal]{IEEEtran}

\usepackage{cite}
\usepackage{amsmath,amssymb}
\usepackage{graphicx}
\usepackage{flafter}
\usepackage{bm}
\usepackage{mathtools}
\usepackage{booktabs}
\usepackage[normalem]{ulem}
\usepackage{multirow}
\usepackage{makecell}
\usepackage{textcomp}
\usepackage[hidelinks]{hyperref}

\newtheorem{remark}{Remark}
\newcommand{\SE}{\mathrm{SE}}
\newcommand{\SO}{\mathrm{SO}}
\newcommand{\se}{\mathfrak{se}}
\newcommand{\so}{\mathfrak{so}}
\newcommand{\Tp}{T_{\mathrm{p}}}

\DeclareMathOperator{\diag}{diag}
\DeclareMathOperator{\vecop}{vec}
\DeclareMathOperator{\MLP}{MLP}
\DeclareMathOperator{\Transformer}{Transformer}

\begin{document}

\title{DA-PHNO: Disturbance-Aware Port-Hamiltonian Neural ODE for Quadrotor Dynamics Modeling under Wind}
%
%
%

\author{Jiyuan~Zheng, Teng~Zhang, Hefeng~Zheng, Hao~Wang and Jian~Yang%
\thanks{This work was financially supported in part by the National Natural Science Foundation of China under Grants T2422001, 624B2014, and 62227813, the China Postdoctoral Science Foundation under Grant Number BX2026459, and the Fundamental Research Funds for the Central Universities. \textit{(Corresponding authors: Jian Yang and Teng Zhang.)}}%
\thanks{Jiyuan Zheng, Teng Zhang, and Hefeng Zheng are with the School
of Automation Science and Electrical Engineering, Beihang University,
Beijing 100191, China (e-mail:
\mbox{\normalfont\upshape\mdseries tzhangbuaa@buaa.edu.cn}).}%
\thanks{Jian Yang is with the School of Automation Science and
Electrical Engineering, Beihang University, Beijing 100191, China,
and also with the Hangzhou International Innovation Institute,
Beihang University, Hangzhou 311115, China (e-mail:
\mbox{\normalfont\upshape\mdseries jyang\_buaa@buaa.edu.cn}).}%
\thanks{Hao Wang is with the Institute of Unmanned Systems, Beihang University, Beijing 100191, China.}%
}

%
%

\markboth{IEEE/ASME Transactions on Mechatronics}%
{Zheng: DA-PHNO for Quadrotor Dynamics Modeling}
%



\maketitle

\begin{abstract}

Accurate dynamics modeling is essential for quadrotor state prediction, planning, and control. By preserving physical structure and energy-balance properties, port-Hamiltonian methods have been widely applied to robot dynamics modeling. However, standard port-Hamiltonian dynamics have limited ability to represent the complex aerodynamic disturbances encountered during wind-disturbed maneuvering flight. To address this challenge, we propose a disturbance-aware port-Hamiltonian neural ordinary differential equation (ODE), termed DA-PHNO, for quadrotor dynamics modeling. DA-PHNO uses port-Hamiltonian dynamics on $\SE(3)$ as a structure-preserving backbone and augments it with a temporal context encoder that infers a latent disturbance context from recent control and motion histories. This context conditions a disturbance-force network that injects an additive generalized force into the momentum dynamics, enabling the model to compensate for
aerodynamic disturbances induced by wind-disturbed maneuvering flight without altering the port-Hamiltonian backbone. The learned dynamics are integrated in continuous time for open-loop rollout prediction.
Experiments on Neural-Fly, a public wind-tunnel benchmark, and WindWall-Quad, our self-collected fan-wall flight dataset, show that our method consistently improves position and velocity rollout prediction over the port-Hamiltonian baseline. Specifically, it reduces the average position and velocity root-mean-square error (RMSE) by 53.1\%  and 56.5\%  on Neural-Fly, and by 15.4\%  and 19.7\%  on WindWall-Quad, respectively.

\end{abstract}

\begin{IEEEkeywords}
Disturbance-aware, neural ordinary differential equation (ODE), port-Hamiltonian dynamics, quadrotor dynamics, state prediction.
\end{IEEEkeywords}

\begin{figure}[!t]
    \centering
    \includegraphics[width=0.95\columnwidth]{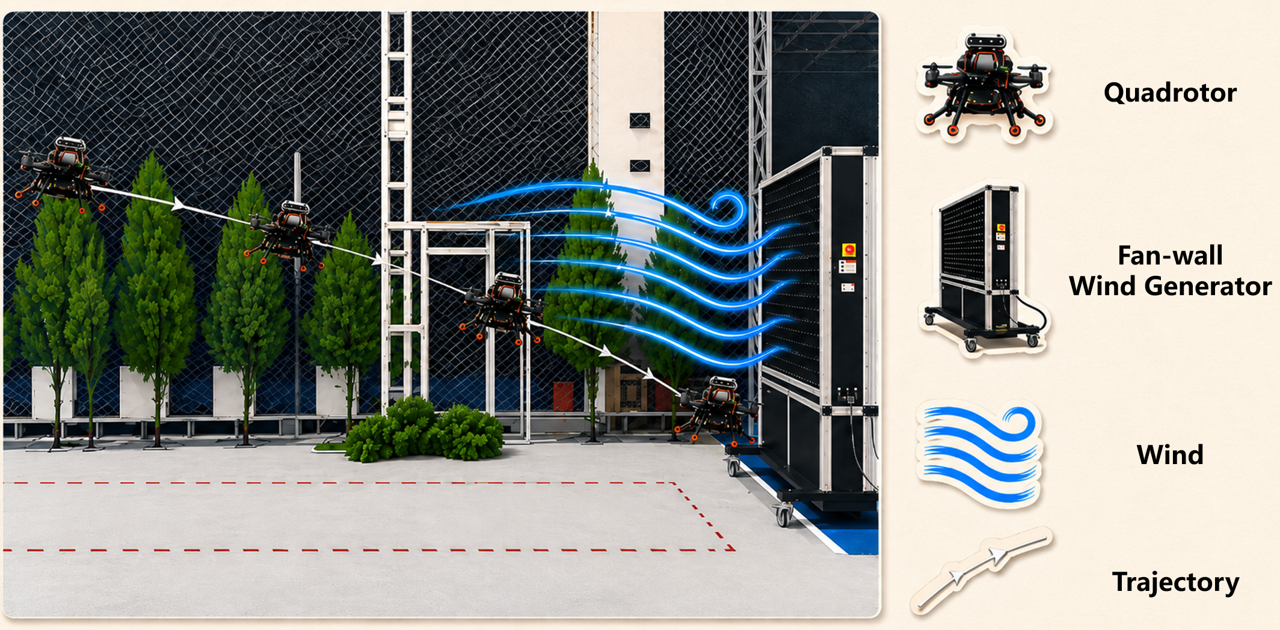}
    \caption{Wind-disturbed maneuvering flight of a quadrotor. Consecutive flight states and the reconstructed trajectory illustrate aerodynamic disturbances induced by wind and maneuvers.}
    \label{fig:wind_disturbed_flight}
\end{figure}

\section{Introduction}

\IEEEPARstart{Q}{uadrotors} have been widely deployed in emergency search and rescue, disaster inspection, and confined-space navigation because of their high maneuverability and flexible deployment. Accurate dynamics modeling is essential for autonomous quadrotor operation, as it supports state prediction, motion planning, trajectory tracking, and navigation. Accordingly, dynamics models are commonly embedded in predictive flight frameworks, including robust nonlinear model predictive control and visual servoing~\cite{zhang2021rnmpc,li2023robocentric}. However, during wind-disturbed maneuvering flight, quadrotors are subject to complex aerodynamic interactions among body motion, rotor-induced flow, and ambient wind~\cite{jeon2021wind,dantu2024adaptive}. Fig.~\ref{fig:wind_disturbed_flight} illustrates these interactions during wind-disturbed maneuvering flight. These interactions introduce nonlinear, time-varying, and partially unmodeled aerodynamic disturbances that are difficult to capture using simplified rigid-body equations or instantaneous state--control mappings alone~\cite{oconnell2022neuralfly,bauersfeld2021neurobem,PIWAN11247234}. Therefore, developing accurate dynamics models for wind-disturbed maneuvering flight remains a fundamental challenge for reliable quadrotor autonomy.

Conventional quadrotor dynamics models are usually derived from nominal rigid-body equations with simplified aerodynamic assumptions. Although such models are interpretable and computationally efficient, they can suffer from substantial model mismatch when aerodynamic disturbances become strong, coupled, or time varying. Purely data-driven methods~\cite{nguyen2011model,pilco2011deisenroth,Williams2017informa,Chua2018deeprl} improve modeling flexibility by learning nonlinear input--output mappings directly from flight data, but they generally lack explicit physical constraints. As a result, the learned dynamics may generalize poorly to out-of-distribution conditions, such as unseen wind fields or maneuvering patterns~\cite{PIWAN11247234}. The key modeling difficulty is thus to improve prediction accuracy under complex disturbances while preserving physical consistency and generalization capability.

Recent studies improve learned dynamics through either online feedback or temporal modeling. Feedback Neural ODEs~\cite{jia2025feedback}, PhyFilter~\cite{jia2026physicsfiltering}, and EVOLVER~\cite{jia2024evolver} use online measurements to correct learned dynamics or disturbance estimates, whereas Rao et al.~\cite{rao2024longhorizon} exploit temporal history and multi-step training for long-horizon quadrotor prediction. However, feedback-based correction requires online measurements, while Rao et al.'s long-horizon predictor remains purely data-driven. This motivates combining temporal context with architecture-level, structure-preserving dynamics.

Recent studies have addressed this difficulty by incorporating physical priors into learned dynamics models~\cite{DeepDynamics10499707}. Existing methods can be broadly categorized into nominal-model-based methods and physics-structured methods~\cite{GU2024104569}. Nominal-model-based methods retain a task-specific physics model as the main prior and introduce learning either to compensate for model mismatch or to regularize training with physics-based constraints. Residual gray-box methods use neural networks or Gaussian processes to model the discrepancy between nominal dynamics and real flight behavior. For example, Neural Lander~\cite{nerulander} learns aerodynamic residuals for quadrotor landing, data-driven MPC combines nominal dynamics with Gaussian-process residual force modeling for high-speed flight~\cite{datempc}, and NeuroBEM~\cite{bauersfeld2021neurobem} integrates blade-element momentum theory with neural residual learning while demonstrating the usefulness of historical flight information. Similar residual-learning ideas have also been introduced into visual--inertial odometry, where temporal networks infer aerodynamic residual forces and torques from control and inertial measurements~\cite{cioffi2025hdvio2}. Another line of work imposes nominal physics as soft constraints during training, as in PINN-based quadrotor modeling~\cite{GU2024104569}, RAMP-Net~\cite{RAMPNet}, PI-TCN~\cite{PITCN9834096}, and PI-WAN~\cite{PIWAN11247234}. These methods improve robustness in windy or otherwise complex environments, but their performance remains closely tied to the validity range of the underlying nominal dynamics model~\cite{PlugandPlayPH}.

Physics-structured methods provide an alternative route by embedding general physical principles directly into the model architecture rather than relying on a complete task-specific nominal model. Representative examples include Lagrangian- and Hamiltonian-structured models, which describe system evolution through energy functions and structured differential equations instead of unconstrained input--output mappings. Lagrangian-based methods~\cite{Lagran2025hu,LI2025102633,lutter2023combining_physics_deep_learning,lutter2019deep_lagrangian_networks,cranmer2020lagrangianneuralnetworks,liu2022manipulator,breese2022physics,liang2025dynamics,li2026Learning} formulate dynamics in generalized coordinates and velocities through the Euler--Lagrange structure. Hamiltonian-based methods~\cite{greydanus2019hamiltonian,chen2020symplecticrecurrentneuralnetworks,neary2023compositional,bertalan2019learning,finzi2020simplifying,zhong2019symplectic,willard2022integrating,ayala2023energyph} parameterize the total energy $\mathcal{H}$ in phase space and generate state evolution through Hamilton's equations. Early Hamiltonian neural networks, such as HNN~\cite{greydanus2019hamiltonian}, learn conservative dynamics by matching the symplectic gradients of a neural Hamiltonian to observed state derivatives. Since derivative supervision is often unavailable or noisy in robotic systems, subsequent works introduced differentiable integrators and neural ordinary differential equation (ODE) formulations to train Hamiltonian models from trajectory-level losses~\cite{chen2020symplecticrecurrentneuralnetworks,zhong2019symplectic}. Dissipative and port-Hamiltonian extensions further incorporate energy dissipation and external input ports, enabling the modeling of nonconservative effects such as friction, drag, and control actuation~\cite{zhong2020dissipative}.

For quadrotor systems, structure preservation must also account for the geometry of rigid-body motion. Most Hamiltonian learning methods are formulated in Euclidean state spaces, whereas quadrotor poses naturally evolve on $\SE(3)$~\cite{yannik2024liegroups}. To preserve both geometric constraints and energy-based structure, Duong \emph{et al.}~\cite{duong2024porthamiltonian} combined Lie-group constraints with port-Hamiltonian dynamics in a neural ODE framework. Their formulation embeds Lie-group kinematics, energy conservation, dissipation, and control ports into a continuous-time learned dynamics model. In quadrotor experiments, it reported lower trajectory-prediction errors than black-box and unstructured Hamiltonian alternatives while maintaining $\SO(3)$ constraints and structured energy behavior. Wang \emph{et al.}~\cite{wang2025symplectic} further encoded Lie-group symmetries and Hamiltonian structure for serial manipulators while improving efficiency through structured matrix sparsity. These studies indicate that physics-structured learning is a principled framework for continuous-time robot dynamics modeling. Nevertheless, existing Hamiltonian and port-Hamiltonian models have limited ability to represent aerodynamic disturbances in wind-disturbed quadrotor maneuvering, particularly when these disturbances are time-varying and only partially observed. They also rarely exploit temporal correlations in multi-source flight data, even though nominal-model-based temporal methods have shown that recent history can improve the modeling of complex flight dynamics~\cite{PITCN9834096}.

To address these limitations, this paper proposes a disturbance-aware port-Hamiltonian neural ODE, termed DA-PHNO, for quadrotor dynamics modeling in wind-disturbed maneuvering flight. Building on port-Hamiltonian dynamics on $\SE(3)$ as a physics-structured backbone~\cite{duong2024porthamiltonian}, the proposed model introduces a temporal context encoder to infer a latent disturbance context from recent control and motion histories. This context conditions a disturbance-force network, which parameterizes an additive disturbance generalized force in the momentum dynamics. In this way, DA-PHNO compensates for aerodynamic disturbances induced by wind and maneuvers while preserving the geometric constraints and energy-based structure of the port-Hamiltonian formulation. Future states are predicted through continuous-time open-loop rollout of the learned dynamics.

The main contributions of this paper are summarized as follows:
\begin{enumerate}
    \item A Transformer-based temporal context encoder is introduced to infer latent disturbance context from recent control and motion histories. The inferred context conditions the disturbance-force network without modifying the port-Hamiltonian backbone.

    \item Building on this inferred disturbance context, DA-PHNO is proposed for quadrotor dynamics modeling in wind-disturbed maneuvering flight. Unlike the Lie-group port-Hamiltonian neural ODE baseline~\cite{duong2024porthamiltonian}, DA-PHNO uses the context-conditioned disturbance-force network to generate a disturbance generalized force and injects it into the momentum dynamics on $\SE(3)$. This design enables aerodynamic disturbances to be modeled while preserving the geometric and energy-based structure of the backbone.

    \item The proposed model is evaluated on both the public Neural-Fly benchmark and our self-collected WindWall-Quad flight data, demonstrating improved open-loop rollout prediction across wind-tunnel and fan-wall flight conditions.
\end{enumerate}

Section~II introduces the prediction problem and mathematical background. Section~III presents DA-PHNO and its training objective. Sections~IV and V report the experiments and conclusions.

\section{Background}
We formulate open-loop quadrotor prediction under wind disturbances and introduce the $\SE(3)$ and port-Hamiltonian notation used throughout the paper.
\subsection{Problem Formulation}

We consider learning a continuous-time quadrotor dynamics model under complex aerodynamic disturbances. The physical state and control input at time $t$ are
\begin{equation}
\mathbf{x}_t =
\left(
\mathbf{p}_t,
\mathbf{R}_t,
\mathbf{v}_t,
\boldsymbol{\omega}_t
\right),
\qquad
\mathbf{u}_t \in \mathbb{R}^{4},
\end{equation}
Here, $\mathbf{p}_t$ is the inertial-frame position and $\mathbf{R}_t\in\SO(3)$ is the attitude. The vectors $\mathbf{v}_t$ and $\boldsymbol{\omega}_t$ are body-frame linear and angular velocities, and $\mathbf{u}_t$ denotes the four rotor commands.

Because wind-induced aerodynamic disturbances are time-varying and partially observed, the instantaneous pair $(\mathbf{x}_t,\mathbf{u}_t)$ may not determine the current disturbance condition. We therefore use a history window of length $L$,
\begin{equation}
\mathcal{W}_t =
\left\{
\mathbf{R}_{t-L:t-1},
\mathbf{v}_{t-L:t-1},
\boldsymbol{\omega}_{t-L:t-1},
\mathbf{u}_{t-L:t-1}
\right\}.
\end{equation}
Given $\mathbf{x}_t$, $\mathbf{u}_t$, and $\mathcal{W}_t$, the goal is to learn the vector field
\begin{equation}
\dot{\mathbf{x}}_t =
f_{\Theta}\!\left(\mathbf{x}_t,\mathbf{u}_t,\mathcal{W}_t\right),
\end{equation}
where $\Theta$ denotes all learnable parameters. For a prediction offset $\tau\in[0,\Tp]$, the future state is obtained by integrating this field:
\begin{equation}
\hat{\mathbf{x}}_{t+\tau}
=
\mathbf{x}_t
+
\int_{t}^{t+\tau}
f_{\Theta}\!\left(\hat{\mathbf{x}}_s,\mathbf{u}_s,\mathcal{W}_t\right)\,ds.
\end{equation}
Training minimizes the mismatch between the predicted and measured trajectories over the prediction horizon.

\subsection{Geometric Representation of Rigid-Body Motion on \texorpdfstring{$\SE(3)$}{SE(3)}}

The quadrotor pose is represented on the special Euclidean group $\SE(3)=\SO(3)\ltimes\mathbb{R}^{3}$, with $\ltimes$ denoting the semidirect product:
\begin{equation}
\mathbf{q}_t =
\left[
\begin{array}{cc}
\mathbf{R}_t & \mathbf{p}_t\\
\mathbf{0}^{\top} & 1
\end{array}
\right]
\in \SE(3),
\end{equation}
and the body-frame generalized velocity is
\begin{equation}
\label{eq:body_generalized_velocity}
\boldsymbol{\zeta}_t
=
\left[
\mathbf{v}_t^{\top},
\boldsymbol{\omega}_t^{\top}
\right]^{\top}
\in\mathbb{R}^{6},
\end{equation}
with the corresponding twist matrix
\begin{equation}
\boldsymbol{\xi}_t
=
\widehat{\boldsymbol{\zeta}}_t
=
\left[
\begin{array}{cc}
\widehat{\boldsymbol{\omega}}_t & \mathbf{v}_t\\
\mathbf{0}^{\top} & 0
\end{array}
\right]
\in \se(3).
\end{equation}
Here, $(\cdot)^\wedge$ maps $\mathbb{R}^{3}$ to $\so(3)$ and, for the six-dimensional generalized velocity, $\mathbb{R}^{6}$ to $\se(3)$ as defined above. The tangent map of left translation maps the body-frame twist to the tangent vector at $\mathbf{q}_t$, giving the kinematics
\begin{equation}
\dot{\mathbf{q}}_t
=
T_eL_{\mathbf{q}_t}(\boldsymbol{\xi}_t)
=
\mathbf{q}_t\boldsymbol{\xi}_t.
\end{equation}
Equivalently,
\begin{equation}
\dot{\mathbf{p}}_t
=
\mathbf{R}_t\mathbf{v}_t,
\qquad
\dot{\mathbf{R}}_t
=
\mathbf{R}_t\widehat{\boldsymbol{\omega}}_t.
\end{equation}
In continuous time, these kinematics preserve $\mathbf{R}_t\in\SO(3)$ and $\mathbf{q}_t\in\SE(3)$. In the Hamiltonian equations below, $T_e^{*}L_{\mathbf{q}_t}$ maps configuration-space covectors to body-frame generalized forces. The operator $\operatorname{ad}^{*}$ represents momentum coupling induced by the non-commutative structure of $\SE(3)$.

\subsection{Port-Hamiltonian Structure on \texorpdfstring{$\SE(3)$}{SE(3)}}

For port-Hamiltonian dynamics on $\SE(3)$, the state is expressed by the configuration $\mathbf{q}_t$ and the body-frame generalized momentum
\begin{equation}
\boldsymbol{\pi}_t
=
\left[
\boldsymbol{\pi}_{v,t}^{\top},
\boldsymbol{\pi}_{\omega,t}^{\top}
\right]^{\top},
\end{equation}
where $\boldsymbol{\pi}_{v,t}$ and $\boldsymbol{\pi}_{\omega,t}$ are translational and rotational momenta. With a positive-definite generalized inertia matrix $\mathbf{M}(\mathbf{q}_t)$, the Hamiltonian is
\begin{equation}
H(\mathbf{q}_t,\boldsymbol{\pi}_t)
=
\frac{1}{2}
\boldsymbol{\pi}_t^{\top}
\mathbf{M}^{-1}(\mathbf{q}_t)
\boldsymbol{\pi}_t
+
\mathcal{V}(\mathbf{q}_t).
\end{equation}
The Hamiltonian-induced generalized velocity and twist are
\begin{equation}
\boldsymbol{\zeta}_{t}
=
\frac{\partial H(\mathbf{q}_t,\boldsymbol{\pi}_t)}
{\partial \boldsymbol{\pi}_t}
\in\mathbb{R}^{6},
\qquad
\boldsymbol{\xi}_{t}
=
\widehat{\boldsymbol{\zeta}}_{t}
\in\se(3).
\end{equation}
The port-Hamiltonian dynamics on $\SE(3)$ are then
\begin{equation}
\dot{\mathbf{q}}_t
=
T_eL_{\mathbf{q}_t}(\boldsymbol{\xi}_{t}),
\end{equation}
\begin{align}
\dot{\boldsymbol{\pi}}_t
=&\,
\operatorname{ad}^{*}_{\boldsymbol{\xi}_{t}}(\boldsymbol{\pi}_t)
-
T_e^{*}L_{\mathbf{q}_t}
\left(
\frac{\partial H(\mathbf{q}_t,\boldsymbol{\pi}_t)}
{\partial \mathbf{q}_t}
\right)
\nonumber\\
&-
\mathbf{D}(\mathbf{q}_t,\boldsymbol{\pi}_t)\boldsymbol{\zeta}_{t}
+
\mathbf{B}(\mathbf{q}_t)\mathbf{u}_t .
\end{align}

Here, $\mathbf{D}(\mathbf{q}_t,\boldsymbol{\pi}_t)\succeq 0$ is the dissipation matrix, and $\mathbf{B}(\mathbf{q}_t)$ maps control inputs to body-frame generalized forces. The four terms in the momentum equation represent Lie-group momentum coupling, configuration-gradient forces, passive dissipation, and control actuation. This structure-preserving formulation is the backbone for the disturbance-aware model in Section~III.

\section{Method}
\begin{figure*}[t]
    \centering
    \includegraphics[width=0.90\textwidth]{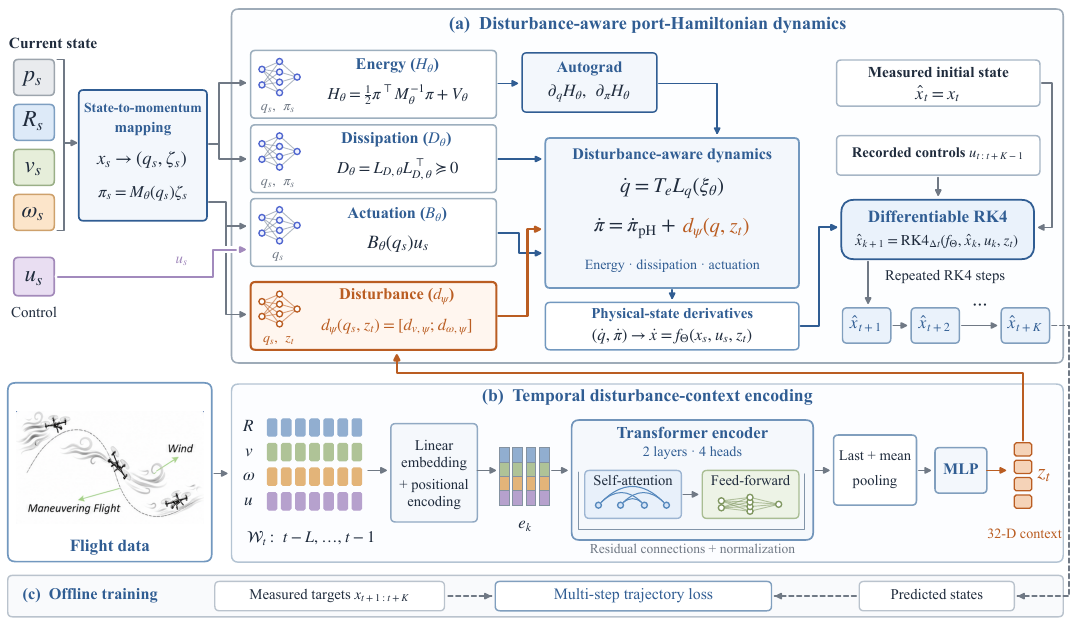}
    \caption{Overview of DA-PHNO. (a) The physical state is mapped to geometric variables and internal momentum. The port-Hamiltonian backbone and context-conditioned disturbance force define derivatives for RK4 integration with recorded controls and no future-state correction. (b) Pre-initialization histories yield a fixed context that conditions only the disturbance network. (c) Predicted states and measured targets define the trajectory loss. Here, $s$ denotes an ODE evaluation time and $t$ denotes rollout initialization.}
    \label{fig:framework}
\end{figure*}

Existing port-Hamiltonian-based models rarely account explicitly for external disturbances. This section presents the proposed DA-PHNO for quadrotor state prediction during maneuvering flight in the presence of wind disturbances. An overview of the proposed method is shown in Fig.~\ref{fig:framework}.

\subsection{Temporal Context Encoding}
\label{subsec:temporal_encoding}

The temporal context encoder summarizes disturbance information that is not reliably observable from the instantaneous state--control pair $(\mathbf{x}_t,\mathbf{u}_t)$. Given the history window $\mathcal{W}_t$, it infers the latent context
\begin{equation}
\mathbf{z}_t
=
E_{\phi}(\mathcal{W}_t)
\in\mathbb{R}^{d_z},
\end{equation}
where $E_{\phi}$ is the temporal context encoder with learnable parameters $\phi$.

For each discrete time step $k=t-L,\ldots,t-1$, the multi-source observation is constructed as
\begin{equation}
\mathbf{s}_k
=
\left[
\mathbf{u}_k^{\top},
\mathbf{v}_k^{\top},
\boldsymbol{\omega}_k^{\top},
\vecop(\mathbf{R}_k)^{\top}
\right]^{\top},
\end{equation}
where $\vecop(\mathbf{R}_k)$ vectorizes the rotation matrix. The control history reflects thrust generation and rotor-induced flow, while linear- and angular-velocity histories characterize airflow-related and body-motion dynamics. Attitude history describes their orientation relative to the body and inertial frames. Absolute position is excluded because the encoder focuses on local disturbance patterns associated with recent motion and control.

Each observation token is first embedded into a hidden feature space with positional encoding:
\begin{equation}
\mathbf{e}_k
=
\mathbf{W}_e\mathbf{s}_k+\mathbf{b}_e+\mathbf{e}^{\mathrm{pos}}_k,
\end{equation}
where $\mathbf{W}_e$ and $\mathbf{b}_e$ are learnable embedding parameters, and $\mathbf{e}^{\mathrm{pos}}_k$ denotes the positional encoding. The embedded sequence is then processed by a Transformer encoder~\cite{NIPS2017transformer}:
\begin{equation}
\left[
\mathbf{h}_{t-L},\ldots,\mathbf{h}_{t-1}
\right]
=
\Transformer_{\phi}
\left(
\mathbf{e}_{t-L},\ldots,\mathbf{e}_{t-1}
\right).
\end{equation}
To obtain a compact summary of the temporal features, we aggregate the encoded sequence as
\begin{equation}
\mathbf{c}_t
=
\left[
\mathbf{h}_{t-1}^{\top},
\frac{1}{L}\sum_{k=t-L}^{t-1}\mathbf{h}_{k}^{\top}
\right]^{\top},
\end{equation}
and compute the latent context through
\begin{equation}
\mathbf{z}_t
=
\MLP_{\phi}(\mathbf{c}_t).
\end{equation}
During each prediction rollout, $\mathbf{z}_t$ is treated as a fixed representation of the current disturbance condition and is used only to condition the disturbance-force network. Consequently, the context modulates the learned disturbance compensation without directly altering the port-Hamiltonian backbone.

\begin{remark}
The latent disturbance context is not intended to replace the physical state. Instead, it supplies history-dependent information that is missing from the instantaneous state--control pair. By conditioning only the disturbance-force network, the temporal encoder adapts the external disturbance compensation while leaving the port-Hamiltonian backbone responsible for rigid-body geometry, passive dissipation, and commanded actuation.
\end{remark}

\subsection{Model Architecture of DA-PHNO}
\label{subsec:ph_architecture}

\begin{figure}[!t]
    \centering
    \includegraphics[width=\columnwidth]{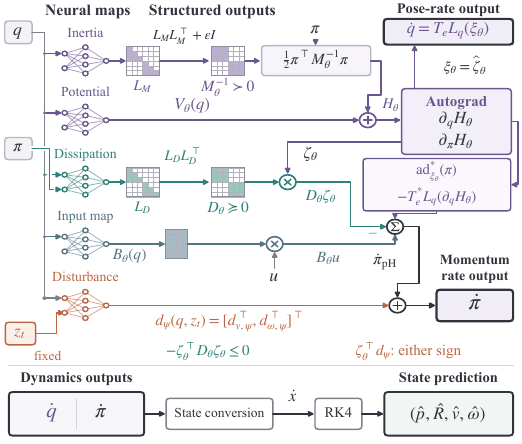}
    \caption{Local computation of DA-PHNO dynamics for open-loop state prediction. Block-triangular factors parameterize inverse inertia (with $\epsilon I$, $\epsilon>0$) and dissipation; $L_M$ and $L_D$ abbreviate the learned factors. The fixed context $z_t$ conditions only the additive disturbance force. Outputs $(\dot q,\dot\pi)$ are converted to physical-state derivatives for RK4 rollout. Repeated symbols identify shared quantities; instantaneous time indices are omitted. Colored/white cells indicate potentially nonzero/structurally zero entries; network node counts are schematic.}
    \label{fig:architecture_detail}
\end{figure}

DA-PHNO combines a port-Hamiltonian backbone on $\SE(3)$ with a history-conditioned disturbance-force network. Fig.~\ref{fig:architecture_detail} details the constrained matrix parameterizations and the distinct contributions of energy, dissipation, actuation, and disturbance to the dynamics.

At each ODE evaluation, the current physical state is first mapped to the $\SE(3)$ configuration $\mathbf{q}_t$ and the body-frame generalized velocity $\boldsymbol{\zeta}_t$ defined in~\eqref{eq:body_generalized_velocity}. The port-Hamiltonian dynamics are evaluated in momentum coordinates. Given the learned generalized inertia matrix, the internal generalized momentum is computed as
\begin{equation}
\boldsymbol{\pi}_t
=
\mathbf{M}_{\theta}(\mathbf{q}_t)\boldsymbol{\zeta}_t.
\end{equation}
Here, $\boldsymbol{\pi}_t$ is an internal variable used by the port-Hamiltonian computation, rather than an additional measured state.

The inverse generalized inertia is parameterized as a block-diagonal positive-definite matrix:
\begin{equation}
\mathbf{M}_{\theta}^{-1}(\mathbf{q}_t)
=
\diag
\left(
\mathbf{M}_{v,\theta}^{-1}(\mathbf{q}_t),
\mathbf{M}_{\omega,\theta}^{-1}(\mathbf{q}_t)
\right),
\end{equation}
where $\mathbf{M}_{v,\theta}^{-1}$ and $\mathbf{M}_{\omega,\theta}^{-1}$ correspond to the translational and rotational components, respectively. Positive definiteness is enforced through Cholesky-type factors with a small diagonal regularization. The neural Hamiltonian is then defined as
\begin{equation}
H_{\theta}(\mathbf{q}_t,\boldsymbol{\pi}_t)
=
\frac{1}{2}
\boldsymbol{\pi}_t^{\top}
\mathbf{M}_{\theta}^{-1}(\mathbf{q}_t)
\boldsymbol{\pi}_t
+
V_{\theta}(\mathbf{q}_t),
\end{equation}
where $V_{\theta}(\mathbf{q}_t)$ is the learned potential-energy function. The Hamiltonian-induced generalized velocity and its associated twist matrix are
\begin{equation}
\boldsymbol{\zeta}_{\theta,t}
=
\frac{\partial H_{\theta}(\mathbf{q}_t,\boldsymbol{\pi}_t)}
{\partial \boldsymbol{\pi}_t}
\in\mathbb{R}^{6},
\qquad
\boldsymbol{\xi}_{\theta,t}
=
\widehat{\boldsymbol{\zeta}}_{\theta,t}
\in\se(3).
\end{equation}
The quantity $\boldsymbol{\zeta}_{\theta,t}$ is the generalized velocity recovered from the internal momentum through the learned Hamiltonian, rather than an additional network output.

Following the port-Hamiltonian structure on $\SE(3)$, the pose dynamics are given by
\begin{equation}
\dot{\mathbf{q}}_t
=
T_eL_{\mathbf{q}_t}
\left(
\boldsymbol{\xi}_{\theta,t}
\right).
\end{equation}
The port-Hamiltonian momentum dynamics are
\begin{align}
\dot{\boldsymbol{\pi}}_{\mathrm{pH},t}
=&\,
\operatorname{ad}^{*}_{\boldsymbol{\xi}_{\theta,t}}
\left(
\boldsymbol{\pi}_t
\right)
-
T_e^{*}L_{\mathbf{q}_t}
\left(
\frac{\partial H_{\theta}(\mathbf{q}_t,\boldsymbol{\pi}_t)}
{\partial \mathbf{q}_t}
\right)
\nonumber\\
&-
\mathbf{D}_{\theta}(\mathbf{q}_t,\boldsymbol{\pi}_t)
\boldsymbol{\zeta}_{\theta,t}
+
\mathbf{B}_{\theta}(\mathbf{q}_t)\mathbf{u}_t ,
\end{align}
where $\mathbf{D}_{\theta}(\mathbf{q}_t,\boldsymbol{\pi}_t)\succeq 0$ is the learned dissipation matrix and $\mathbf{B}_{\theta}(\mathbf{q}_t)$ is the learned control-input map. The Cholesky-style construction $\mathbf{D}_{\theta}=\mathbf{L}_{D,\theta}\mathbf{L}_{D,\theta}^{\top}$ guarantees positive semidefiniteness. Here, $\mathbf{L}_{D,\theta}$ is block diagonal, with learned lower-triangular factors for translational and rotational dissipation. The port-Hamiltonian components are not conditioned on the latent disturbance context $\mathbf{z}_t$. $H_{\theta}$ and $\mathbf{D}_{\theta}$ are parameterized by the instantaneous geometric state and momentum, while $\mathbf{B}_{\theta}$ depends on the current geometric state. This choice separates the structure-preserving port-Hamiltonian dynamics from the history-conditioned disturbance compensation.

The port-Hamiltonian on $\SE(3)$ captures rigid-body dynamics, passive dissipation, and control actuation. However, during wind-disturbed maneuvering flight, the quadrotor may also experience partially observed, time-varying aerodynamic disturbances that are not necessarily dissipative. These disturbances cannot, in general, be fully represented by the positive semidefinite dissipation term
$\mathbf{D}_{\theta}(\mathbf{q}_t,\boldsymbol{\pi}_t)\boldsymbol{\zeta}_{\theta,t}$,
which is designed to model passive energy loss. We therefore introduce an additive disturbance generalized force conditioned on the latent disturbance context:
\begin{equation}
\mathbf{d}_{\psi}(\mathbf{q}_t,\mathbf{z}_t)
=
\left[
\mathbf{d}_{v,\psi}^{\top},
\mathbf{d}_{\omega,\psi}^{\top}
\right]^{\top}
\in\mathbb{R}^{6},
\end{equation}
where $\psi$ denotes the parameters of the disturbance-force network. The translational component $\mathbf{d}_{v,\psi}$ acts on the translational momentum dynamics, while the rotational component $\mathbf{d}_{\omega,\psi}$ acts on the rotational momentum dynamics. Although implemented as a six-dimensional vector, $\mathbf{d}_{\psi}$ is interpreted as a body-frame generalized force because it is added directly to the momentum equation.

The role of this disturbance generalized force differs from the control and dissipation terms in the port-Hamiltonian model. The control term $\mathbf{B}_{\theta}(\mathbf{q}_t)\mathbf{u}_t$ represents commanded actuation generated by the known input $\mathbf{u}_t$, whereas the dissipation term models passive energy loss. Since $\mathbf{D}_{\theta}(\mathbf{q}_t,\boldsymbol{\pi}_t)\succeq0$, its instantaneous power contribution satisfies
\begin{equation}
-
\boldsymbol{\zeta}_{\theta,t}^{\top}
\mathbf{D}_{\theta}(\mathbf{q}_t,\boldsymbol{\pi}_t)
\boldsymbol{\zeta}_{\theta,t}
\leq 0.
\end{equation}
By contrast, the learned disturbance generalized force is not constrained to be dissipative. Its instantaneous power contribution
$\boldsymbol{\zeta}_{\theta,t}^{\top}\mathbf{d}_{\psi}(\mathbf{q}_t,\mathbf{z}_t)$
can be positive, negative, or close to zero, enabling the model to represent both adverse and favorable aerodynamic disturbances induced by wind and maneuvers.

The latent context $\mathbf{z}_t$ conditions only the disturbance-force network and does not parameterize $H_{\theta}$, $\mathbf{D}_{\theta}$, or $\mathbf{B}_{\theta}$. The complete disturbance-aware dynamics are therefore written as
\begin{equation}
\left[
\begin{array}{c}
\dot{\mathbf{q}}_t\\
\dot{\boldsymbol{\pi}}_t
\end{array}
\right]
=
\left[
\begin{array}{c}
T_eL_{\mathbf{q}_t}(\boldsymbol{\xi}_{\theta,t})\\
\dot{\boldsymbol{\pi}}_{\mathrm{pH},t}
+
\mathbf{d}_{\psi}(\mathbf{q}_t,\mathbf{z}_t)
\end{array}
\right].
\end{equation}
\begin{remark}
The disturbance generalized force is modeled separately from the dissipation term because wind-induced aerodynamic disturbances are not necessarily passive. The positive-semidefinite dissipation matrix can only remove mechanical energy, whereas external airflow and aggressive maneuvers may either oppose or assist the vehicle motion depending on the relative airflow and flight state. This separation allows DA-PHNO to preserve the passive port-Hamiltonian dissipation structure while representing non-dissipative aerodynamic disturbance effects through an external generalized force.
\end{remark}

\subsection{Open-Loop Rollout Prediction and Training Objective}

The disturbance-aware dynamics define the physical-state vector field used for differentiable open-loop rollout and multi-step trajectory training:
\begin{equation}
\dot{\mathbf{x}}_t
=
f_{\Theta}(\mathbf{x}_t,\mathbf{u}_t,\mathbf{z}_t),
\qquad
\Theta=\{\theta,\phi,\psi\},
\end{equation}
where $\theta$, $\phi$, and $\psi$ are the parameters of the port-Hamiltonian backbone, temporal context encoder, and disturbance-force network, respectively. At each ODE evaluation, the physical state $\mathbf{x}_t$ is first converted into the geometric variables $(\mathbf{q}_t,\boldsymbol{\zeta}_t)$, and the internal momentum is computed as $\boldsymbol{\pi}_t=\mathbf{M}_{\theta}(\mathbf{q}_t)\boldsymbol{\zeta}_t$. The disturbance-aware port-Hamiltonian model then produces $(\dot{\mathbf{q}}_t,\dot{\boldsymbol{\pi}}_t)$, which must then be converted back into the physical-state derivative.

To make this conversion explicit, let
\begin{equation}
\boldsymbol{\zeta}_{\theta,t}
=
\left[
\mathbf{v}_{\theta,t}^{\top},
\boldsymbol{\omega}_{\theta,t}^{\top}
\right]^{\top}
=
\frac{\partial H_{\theta}(\mathbf{q}_t,\boldsymbol{\pi}_t)}
{\partial \boldsymbol{\pi}_t}.
\end{equation}
From the kinematic equation $\dot{\mathbf{q}}_t=T_eL_{\mathbf{q}_t}(\boldsymbol{\xi}_{\theta,t})$, the translational and rotational derivatives are obtained as
\begin{equation}
\dot{\mathbf{p}}_t=\mathbf{R}_t\mathbf{v}_{\theta,t},
\qquad
\dot{\mathbf{R}}_t=\mathbf{R}_t\widehat{\boldsymbol{\omega}}_{\theta,t}.
\end{equation}
The velocity derivatives are recovered by differentiating the Hamiltonian-induced generalized velocity with respect to time:
\begin{equation}
\dot{\boldsymbol{\zeta}}_{\theta,t}
=
\frac{d}{dt}
\left(
\frac{\partial H_{\theta}(\mathbf{q}_t,\boldsymbol{\pi}_t)}
{\partial \boldsymbol{\pi}_t}
\right)
=
\frac{d}{dt}
\left(
\mathbf{M}_{\theta}^{-1}(\mathbf{q}_t)\boldsymbol{\pi}_t
\right).
\end{equation}
Equivalently,
\begin{equation}
\dot{\boldsymbol{\zeta}}_{\theta,t}
=
\left[
\dot{\mathbf{v}}_t^{\top},
\dot{\boldsymbol{\omega}}_t^{\top}
\right]^{\top},
\end{equation}
where the time derivative is evaluated during ODE rollout through automatic differentiation of the learned Hamiltonian quantities. Therefore, the disturbance-aware port-Hamiltonian state equations induce the physical-state derivative

\begin{equation}
\dot{\mathbf{x}}_t
=
\left(
\dot{\mathbf{p}}_t,
\dot{\mathbf{R}}_t,
\dot{\mathbf{v}}_t,
\dot{\boldsymbol{\omega}}_t
\right),
\end{equation}
which is the vector field integrated by the ODE solver.

Given the history window $\mathcal{W}_t$, the latent disturbance context is first computed as
\begin{equation}
\mathbf{z}_t
=
E_{\phi}(\mathcal{W}_t).
\end{equation}
Let $\Tp$ denote the prediction horizon and let $\tau\in[0,\Tp]$ denote the continuous prediction time offset from the current time $t$. Starting from the current state $\mathbf{x}_t$, the ODE solver recursively integrates the vector field to obtain the predicted future state
\begin{equation}
\begin{aligned}
\hat{\mathbf{x}}_{t+\tau}
&=
\mathbf{x}_t
+
\int_t^{t+\tau}
f_{\Theta}
\left(
\hat{\mathbf{x}}_s,
\mathbf{u}_s,
\mathbf{z}_t
\right)\,ds,\\
\hat{\mathbf{x}}_{t+\tau}
&\triangleq
\left(
\hat{\mathbf{p}}_{t+\tau},
\hat{\mathbf{R}}_{t+\tau},
\hat{\mathbf{v}}_{t+\tau},
\hat{\boldsymbol{\omega}}_{t+\tau}
\right).
\end{aligned}
\end{equation}
The differentiable ODE solver integrates this field with $\mathbf{z}_t$ fixed throughout the rollout and $\mathbf{u}_s$ supplied by the available control sequence.

For discrete training samples, we define
\begin{equation}
\tau_k=k\Delta t,
\qquad
k=1,\ldots,K,
\qquad
\Tp=K\Delta t.
\end{equation}
The model is trained by minimizing the trajectory prediction loss
\begin{equation}
\label{eq:rollout_training_loss}
\mathcal{L}
=\sum_{k=1}^{K}
\ell\left(\hat{\mathbf{x}}_{t+\tau_k},\mathbf{x}_{t+\tau_k}\right).
\end{equation}
The state error consists of position, attitude, linear-velocity, and angular-velocity terms:
\begin{equation}
\label{eq:state_training_loss}
\begin{aligned}
\ell={}&\lambda_p\left\|\hat{\mathbf{p}}-\mathbf{p}\right\|_2^2
+\lambda_R\ell_R
+\lambda_v\left\|\hat{\mathbf{v}}-\mathbf{v}\right\|_2^2\\
&+\lambda_{\omega}\left\|\hat{\boldsymbol{\omega}}-\boldsymbol{\omega}\right\|_2^2,
\end{aligned}
\end{equation}
where $\lambda_p$, $\lambda_R$, $\lambda_v$, and $\lambda_{\omega}$ are weighting coefficients. Before evaluating the attitude loss, predicted and reference rotation matrices are mapped onto $\SO(3)$ by differentiable row-wise Gram--Schmidt orthonormalization. Using these orthonormalized matrices, denoted here by $\hat{\mathbf{R}}$ and $\mathbf{R}$, the attitude error is
\begin{equation}
\label{eq:attitude_training_loss}
\ell_R=\left\|\left(\log_{\SO(3)}
\left(\hat{\mathbf{R}}\mathbf{R}^{\top}\right)\right)^{\vee}\right\|_2^2,
\end{equation}
where $\log_{\SO(3)}(\cdot)$ maps a rotation matrix to the Lie algebra $\so(3)$, and $(\cdot)^{\vee}$ maps the resulting skew-symmetric matrix to a vector in $\mathbb{R}^{3}$. This orthonormalization is applied for loss evaluation and is not fed back into the RK4 rollout. All modules are trained end-to-end by backpropagating the trajectory loss through the differentiable ODE solver.

\section{Experimental Results}

We tested whether history-conditioned disturbance modeling improves open-loop prediction beyond the port-Hamiltonian backbone under held-out winds, using Neural-Fly and WindWall-Quad.

\subsection{Experimental Platforms and Dataset Protocol}
\label{subsec:experimental_platforms}

\begin{figure*}[!t]
    \centering
    \includegraphics[width=0.95\textwidth]{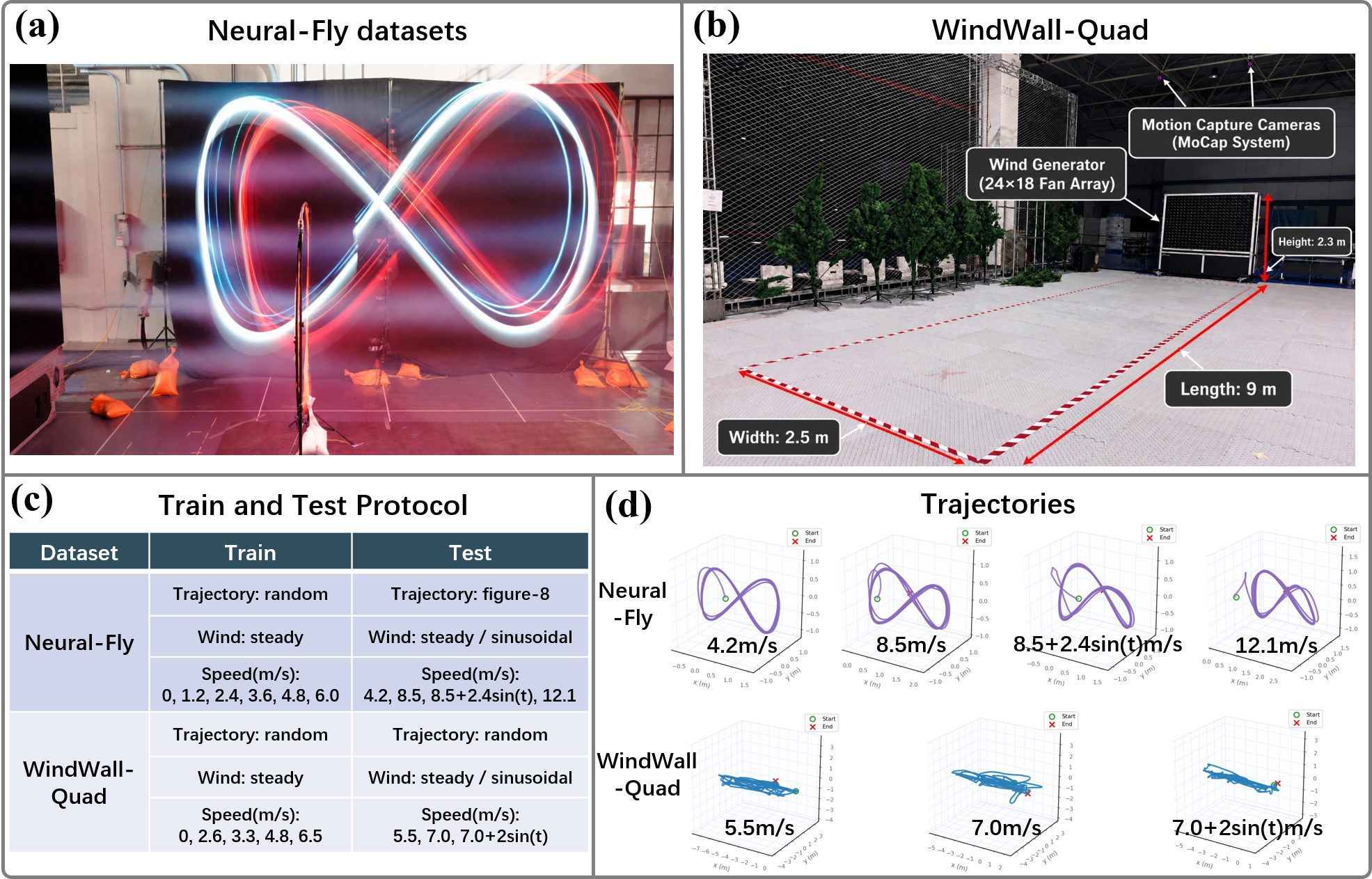}
    \caption{Experimental platforms and dataset protocol. Neural-Fly provides public wind-tunnel data, whereas WindWall-Quad is our self-collected fan-wall dataset. Both datasets evaluate open-loop prediction under held-out wind conditions and maneuvering trajectories. Panel (a) is adapted from O'Connell et al.~\cite{oconnell2022neuralfly}.}
    \label{fig:experimental_protocol}
\end{figure*}

Fig.~\ref{fig:experimental_protocol} summarizes the platforms and held-out evaluation protocols.

\subsubsection{Neural-Fly}

Neural-Fly~\cite{oconnell2022neuralfly} is a public benchmark from the Caltech Real Weather Wind Tunnel. Its custom-built $2.6\,\mathrm{kg}$ quadrotor carries a PX4-based Pixhawk controller and Raspberry Pi 4 computer. The $3\,\mathrm{m}\times3\,\mathrm{m}\times5\,\mathrm{m}$ test section uses 1296 independently controlled fans. Evaluation tests generalization from randomized trajectories in moderate constant winds to held-out figure-eight maneuvers, stronger winds, and time-varying winds.

Development data cover no wind and constant winds of 1.2, 2.4, 3.6, 4.8, and 6.0 m/s. Held-out winds are constant at 4.2, 8.5, and 12.1 m/s, or sinusoidal at $8.5+2.4\sin(t)$ m/s (period $2\pi\,\mathrm{s}$). Training and validation use six development recordings: 36,188 samples over 12.06 min, with one randomized trajectory of 119.94--121.94 s per condition. Four held-out recordings contain 10,048 samples over 3.35 min, with one figure-eight trajectory of 50.20--50.26 s per condition. The ten recordings total 15.41 min. Motion-capture positions were acquired at 50 Hz~\cite{oconnell2022neuralfly}; the supplied state and PWM records are synchronized at 50 Hz ($\Delta t=0.02\,\mathrm{s}$).

\subsubsection{WindWall-Quad}

Our self-collected WindWall-Quad dataset evaluates DA-PHNO on a different quadrotor platform and wind-generation system. A custom-built $2.39\,\mathrm{kg}$ quadrotor carries a PX4-based Pixhawk V6X V2 controller and NVIDIA Jetson Orin NX Super computer. Flights use a motion-capture arena of approximately $9\,\mathrm{m}\times2.5\,\mathrm{m}\times2.3\,\mathrm{m}$ and a programmable $24\times18$ fan wall.

Each wind setting was calibrated using anemometer measurements at three locations in the rectangular flight area: nearest to the fan wall, farthest from it, and at the center. Their mean defined the representative wind speed; deviations were within $\pm0.2\,\mathrm{m/s}$ for most settings.

Development data cover no wind and calibrated constant winds of approximately 2.6, 3.3, 4.8, and 6.5 m/s. Held-out winds are constant at 5.5 and 7.0 m/s, or sinusoidal at $7.0+2\sin(t)$ m/s (period $2\pi\,\mathrm{s}$). All development and held-out recordings use randomized trajectories. The held-out wind conditions test wind-level interpolation, stronger-wind extrapolation, and prediction under time-varying disturbances.

Training and validation use five development recordings: 17,995 samples over 14.99 min, with one recording of 136.45--217.29 s per condition. Three held-out recordings contain 10,041 samples over 8.36 min, with one recording of 149.09--185.59 s per condition. The eight recordings total 23.36 min. Motion-capture positions and velocities are linearly interpolated to PWM timestamps; attitudes use quaternion spherical interpolation. Synchronized records are approximately 20 Hz, and integration uses fixed $\Delta t=0.05\,\mathrm{s}$.

\subsubsection{Common Evaluation Protocol}

All temporal models receive the same pre-initialization history $\mathcal{W}_t$, measured initial state $\mathbf{x}_t$, and recorded rollout controls. History spans $1.00\,\mathrm{s}$: $L=50$ samples on Neural-Fly and $L=20$ on WindWall-Quad. DA-PHNO training horizons are $K_{\mathrm{tr}}=20$ and $K_{\mathrm{tr}}=8$, respectively, both $0.40\,\mathrm{s}$. All methods share test recordings, evaluation horizons, and metrics, without future measured-state corrections.

\subsection{Implementation Details}
\label{subsec:implementation_details}

Models are trained separately per platform using chronological training and validation portions of development recordings; tests use completely separate held-out wind recordings. All temporal models use guard intervals matching their data-window spans to prevent history and target samples from overlapping across training and validation; DA-PHNO uses $L+K_{\mathrm{tr}}$ frames. States provide supervision; PWM is scaled by $10^{-3}$.

The DA-PHNO encoder receives 19-channel histories of PWM, body-frame linear and angular velocities, and rotation-matrix entries. The Transformer has two layers, four attention heads, and width 256, producing a 32-dimensional disturbance context. The port-Hamiltonian and disturbance networks use hidden widths of 400 with tanh activations. All encoder variants share this context dimension and dynamics backbone.

The mass and inertia networks are initialized using platform parameters and remain trainable. DA-PHNO uses Adam for at most 320 epochs, with batch sizes of 768 and 1024 on Neural-Fly and WindWall-Quad, respectively. Cosine annealing decreases the learning rate from $8\times10^{-4}$ to $5\times10^{-5}$. The position, attitude, velocity, and angular-velocity weights in~\eqref{eq:state_training_loss} are $(2,2,1,0.2)$. Checkpoints are selected by validation loss. Rollouts use fixed-step RK4 with $\Delta t=0.02$ or $0.05\,\mathrm{s}$ and the recorded control sequence with zero-order hold.

\subsection{Compared Methods and Evaluation Metrics}
\label{subsec:experimental_methods_metrics}

We compare DA-PHNO with three reference models. Baseline follows Duong \emph{et al.}'s $\SE(3)$ port-Hamiltonian neural ODE~\cite{duong2024porthamiltonian}\footnote{\url{https://github.com/thaipduong/LieGroupHamDL}}, without the proposed disturbance context. Rao et al.~\cite{rao2024longhorizon} learn dynamics from state--control histories using a black-box TCN without explicit physics constraints. Our adaptation of their official implementation\footnote{\url{https://github.com/arplaboratory/long-horizon-dynamics}} uses decoupled increment predictors, multi-step velocity and attitude losses, and batch normalization as described in their paper. PI-TCN~\cite{PITCN9834096} is independently implemented using the architecture and training objective described in the original paper. It predicts linear and angular accelerations from state--control histories, with nominal quadrotor dynamics as a soft training constraint. Following its original formulation, accelerations are converted to full-state derivatives and recursively integrated with RK4 to predict position, attitude, linear velocity, and angular velocity. The nominal model uses platform mass, inertia, geometry, and actuation parameters obtained from available platform specifications or identified from the corresponding development data. The DA-PHNO-MLP, DA-PHNO-TCN, and DA-PHNO-Transformer variants compare three context encoders within the same dynamics architecture.

Both temporal models use recorded PWM in place of motor speed and use the same history duration as DA-PHNO. For Rao et al.'s model, position is obtained by integrating the predicted velocity. PI-TCN retains acceleration MSE and nominal-physics regularization with a PWM-based thrust map.

Evaluation uses stride-one windows under the common information protocol described above. We report position, attitude, linear-velocity, and angular-velocity root-mean-square errors (RMSEs) in m, rad, m/s, and rad/s, respectively. Attitude error is the geodesic angle on $\SO(3)$. For each recording, squared errors are pooled over all valid windows and prediction steps before taking the square root. Cross-condition summaries average recording-level RMSEs with equal weights.

The main evaluation uses 30 prediction steps (0.60 s) on Neural-Fly and 20 steps (1.00 s) on WindWall-Quad. For long-horizon evaluation, $K_{\mathrm{eval}}$ takes the values 1, 5, 10, 15, 20, 30, 40, 50, 60, and 70 on Neural-Fly, and 1, 3, 5, 8, 10, 13, 16, 20, 25, and 30 on WindWall-Quad. All four Neural-Fly and three WindWall-Quad wind conditions contribute to these comparisons. In the tables, lower values are better; bold and underlined entries indicate the best and second-best values.

\subsection{Prediction Performance at the Main Evaluation Horizon}
\label{subsec:main_prediction_results}

\begin{table*}[!t]
\centering
\caption{Full-state open-loop rollout prediction RMSE on held-out Neural-Fly conditions. The evaluation horizon is $K_{\mathrm{eval}}=30$ (0.60 s).}
\label{tab:neuralfly_full_rmse_h20_e30_windspeed}
\scriptsize
\setlength{\tabcolsep}{1.8pt}
\renewcommand{\arraystretch}{1.05}
\resizebox{\textwidth}{!}{%
\begin{tabular}{ccccccccccccccccc}
\toprule
\multirow[c]{3}{*}{\makecell[c]{Method}}
& \multicolumn{16}{c}{Wind speed (m/s)} \\
\cmidrule(lr){2-17}
& \multicolumn{4}{c}{4.2}
& \multicolumn{4}{c}{8.5}
& \multicolumn{4}{c}{12.1}
& \multicolumn{4}{c}{$8.5+2.4\sin(t)$} \\
\cmidrule(lr){2-5}
\cmidrule(lr){6-9}
\cmidrule(lr){10-13}
\cmidrule(lr){14-17}
& \makecell[c]{Pos.\\(m)} & \makecell[c]{Att.\\(rad)} & \makecell[c]{Vel.\\(m/s)} & \makecell[c]{$\omega$\\(rad/s)}
& \makecell[c]{Pos.\\(m)} & \makecell[c]{Att.\\(rad)} & \makecell[c]{Vel.\\(m/s)} & \makecell[c]{$\omega$\\(rad/s)}
& \makecell[c]{Pos.\\(m)} & \makecell[c]{Att.\\(rad)} & \makecell[c]{Vel.\\(m/s)} & \makecell[c]{$\omega$\\(rad/s)}
& \makecell[c]{Pos.\\(m)} & \makecell[c]{Att.\\(rad)} & \makecell[c]{Vel.\\(m/s)} & \makecell[c]{$\omega$\\(rad/s)} \\
\midrule
Baseline
& 0.0624 & \uline{0.0582} & 0.2649 & \uline{0.2134}
& 0.1584 & 0.1156 & 0.5932 & 0.4314
& 0.3898 & 0.3386 & 1.4808 & 1.2964
& 0.1662 & 0.1336 & 0.6407 & 0.5072 \\

Rao et al.
& 0.1011 & 0.1232 & 0.4692 & 0.5209
& 0.2329 & 0.1292 & 0.9047 & 0.5198
& 0.5433 & 0.2475 & 1.9612 & 0.8866
& 0.2424 & 0.1570 & 0.9530 & 0.6163 \\

PI-TCN
& 0.1082 & 0.0866 & 0.4588 & 0.3454
& 0.2143 & \uline{0.0828} & 0.8507 & \uline{0.3250}
& 0.4938 & \textbf{0.1174} & 2.0497 & \textbf{0.4783}
& 0.2151 & \uline{0.0858} & 0.8759 & \uline{0.3343} \\
\midrule
DA-PHNO-MLP
& 0.0493 & 0.0650 & \uline{0.1832} & 0.2426
& 0.1114 & 0.1030 & 0.3838 & 0.3960
& \uline{0.2992} & 0.2367 & \uline{1.1453} & 0.9415
& 0.1125 & 0.1009 & 0.4357 & 0.3987 \\

DA-PHNO-TCN
& \uline{0.0488} & 0.0629 & 0.1898 & 0.2389
& \uline{0.0928} & 0.0917 & \uline{0.2988} & 0.3387
& 0.3072 & 0.2642 & 1.1673 & 1.0004
& \uline{0.1008} & 0.1066 & \uline{0.3810} & 0.4049 \\

DA-PHNO-Transformer
& \textbf{0.0382} & \textbf{0.0525} & \textbf{0.1386} & \textbf{0.1988}
& \textbf{0.0623} & \textbf{0.0801} & \textbf{0.1916} & \textbf{0.3178}
& \textbf{0.1965} & \uline{0.2279} & \textbf{0.7202} & \uline{0.8335}
& \textbf{0.0675} & \textbf{0.0825} & \textbf{0.2465} & \textbf{0.3221} \\
\bottomrule
\end{tabular}%
}
\end{table*}

\begin{table*}[!t]
\centering
\caption{Full-state open-loop rollout prediction RMSE on held-out WindWall-Quad conditions. The evaluation horizon is $K_{\mathrm{eval}}=20$ (1.00 s).}
\label{tab:windwall_full_rmse_h8_e20_windspeed}
\scriptsize
\setlength{\tabcolsep}{2.6pt}
\renewcommand{\arraystretch}{1.05}
\resizebox{\textwidth}{!}{%
\begin{tabular}{ccccccccccccc}
\toprule
\multirow[c]{3}{*}{\makecell[c]{Method}}
& \multicolumn{12}{c}{Wind speed (m/s)} \\
\cmidrule(lr){2-13}
& \multicolumn{4}{c}{5.5}
& \multicolumn{4}{c}{7.0}
& \multicolumn{4}{c}{$7.0+2\sin(t)$} \\
\cmidrule(lr){2-5}
\cmidrule(lr){6-9}
\cmidrule(lr){10-13}
& \makecell[c]{Pos.\\(m)} & \makecell[c]{Att.\\(rad)} & \makecell[c]{Vel.\\(m/s)} & \makecell[c]{$\omega$\\(rad/s)}
& \makecell[c]{Pos.\\(m)} & \makecell[c]{Att.\\(rad)} & \makecell[c]{Vel.\\(m/s)} & \makecell[c]{$\omega$\\(rad/s)}
& \makecell[c]{Pos.\\(m)} & \makecell[c]{Att.\\(rad)} & \makecell[c]{Vel.\\(m/s)} & \makecell[c]{$\omega$\\(rad/s)} \\
\midrule
Baseline
& 0.1442 & 0.1882 & 0.3962 & \textbf{0.5191}
& 0.1415 & 0.1840 & 0.3682 & 0.4736
& 0.1582 & 0.1499 & 0.3685 & 0.4506 \\

Rao et al.
& 0.1832 & 0.2083 & 0.4720 & 0.5737
& 0.1338 & \textbf{0.1373} & 0.3414 & \textbf{0.4048}
& 0.1465 & 0.1417 & 0.3066 & 0.4583 \\

PI-TCN
& 0.2097 & 0.3595 & 0.5196 & 0.9266
& 0.1764 & 0.2762 & 0.4386 & 0.7444
& 0.1924 & 0.2802 & 0.4283 & 0.7498 \\
\midrule
DA-PHNO-MLP
& 0.1405 & \uline{0.1879} & 0.3525 & 0.5265
& 0.1359 & 0.1675 & 0.3366 & 0.4543
& 0.1502 & 0.1410 & 0.3155 & \uline{0.4494} \\

DA-PHNO-TCN
& \textbf{0.1272} & 0.2211 & \uline{0.3478} & 0.6029
& \uline{0.1132} & \uline{0.1385} & \uline{0.3026} & \uline{0.4280}
& \uline{0.1405} & \uline{0.1409} & \uline{0.3019} & 0.4591 \\

DA-PHNO-Transformer
& \uline{0.1298} & \textbf{0.1845} & \textbf{0.3383} & \uline{0.5258}
& \textbf{0.1107} & 0.1740 & \textbf{0.2905} & 0.4738
& \textbf{0.1350} & \textbf{0.1362} & \textbf{0.2804} & \textbf{0.4455} \\
\bottomrule
\end{tabular}%
}
\end{table*}

\subsubsection{Results on Neural-Fly}

Table~\ref{tab:neuralfly_full_rmse_h20_e30_windspeed} compares full-state prediction under the four held-out Neural-Fly wind conditions. DA-PHNO-Transformer obtains the lowest position and velocity RMSE in each condition. At 12.1 m/s, position RMSE decreases from 0.3898 m for Baseline to 0.1965 m, while velocity RMSE decreases from 1.4808 to 0.7202 m/s. Averaged over the four conditions, Rao et al. and PI-TCN yield position RMSEs of 0.2799 and 0.2578 m, respectively, compared with 0.0911 m for DA-PHNO-Transformer. Their corresponding velocity RMSEs are 1.0720, 1.0588, and 0.3242 m/s. The translational advantage also holds under the time-varying $8.5+2.4\sin(t)$ m/s wind profile.

Rotational accuracy is less consistent across wind conditions. DA-PHNO-Transformer achieves the lowest attitude and angular-velocity RMSE at 4.2 and 8.5 m/s and under time-varying wind. At 12.1 m/s, however, its errors reach 0.2279 rad and 0.8335 rad/s, compared with 0.1174 rad and 0.4783 rad/s for PI-TCN. Across the four conditions, DA-PHNO-Transformer averages 0.1108 rad and 0.4181 rad/s, exceeding PI-TCN's 0.0932 rad and 0.3707 rad/s.

\subsubsection{Results on WindWall-Quad}

Table~\ref{tab:windwall_full_rmse_h8_e20_windspeed} shows smaller translational differences on WindWall-Quad. Across the three wind conditions, the model of Rao et al. achieves 0.1545 m position RMSE and 0.3733 m/s velocity RMSE; PI-TCN achieves 0.1928 m and 0.4622 m/s. The DA-PHNO variants span 0.1252--0.1422 m and 0.3031--0.3349 m/s. DA-PHNO-Transformer has the lowest velocity RMSE in all three conditions and the lowest position RMSE at 7.0 m/s and under sinusoidal wind. DA-PHNO-TCN has the lowest position error at 5.5 m/s.

DA-PHNO-Transformer also has the lowest attitude and angular-velocity errors under sinusoidal wind, but its rotational accuracy is weaker in some steady-wind conditions. At 7.0 m/s, its errors are 0.1740 rad and 0.4738 rad/s, compared with 0.1373 rad and 0.4048 rad/s for Rao et al. At 5.5 m/s, Baseline achieves a slightly lower angular-velocity RMSE of 0.5191 rad/s, versus 0.5258 rad/s for DA-PHNO-Transformer. With separate training on each platform, DA-PHNO improves position and linear-velocity prediction, although rotational errors remain higher in some wind conditions.

\subsection{Long-Horizon Rollout Prediction}
\label{subsec:long_horizon_prediction}

\begin{figure}[!t]
    \centering
    \includegraphics[width=\linewidth]{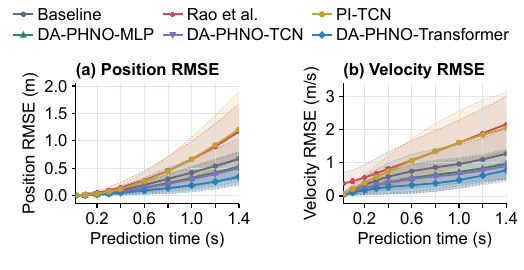}
    \caption{Long-horizon Neural-Fly rollout over four wind conditions. Curves show scene-averaged RMSE over the full prediction interval. Shaded widths summarize segment-RMSE standard deviations across rollout windows.}
    \label{fig:neuralfly_long_horizon_rmse}
\end{figure}

\begin{figure}[!t]
    \centering
    \includegraphics[width=\linewidth]{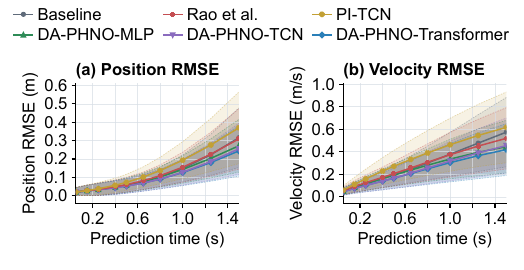}
    \caption{Long-horizon WindWall-Quad rollout over the three held-out recordings used in Table~\ref{tab:windwall_full_rmse_h8_e20_windspeed}, with equal recording weights. Curves and shading follow the definitions in Fig.~\ref{fig:neuralfly_long_horizon_rmse}.}
    \label{fig:windwall_long_horizon_rmse}
\end{figure}

\subsubsection{Results on Neural-Fly}

Fig.~\ref{fig:neuralfly_long_horizon_rmse} evaluates error accumulation beyond the training horizon on Neural-Fly. DA-PHNO-Transformer has the lowest position RMSE from 0.10~s onward and the lowest velocity RMSE at 1.40~s. At 0.02~s, the model of Rao et al. has a slightly lower position error, 0.0017~m versus 0.0019~m. Averaged across horizons, DA-PHNO-Transformer has position and velocity \mbox{RMSEs} of 0.1116~m and 0.3356~m/s, compared with 0.2325~m and 0.6549~m/s for Baseline. At 1.40~s, DA-PHNO-Transformer obtains 0.3426~m and 0.7709~m/s. The model of Rao et al. yields a position RMSE of 1.1676~m and a velocity RMSE of 2.1599~m/s. The corresponding errors for PI-TCN are 1.2060~m and 2.0474~m/s. The translational advantage therefore persists over the tested horizons beyond the 0.40~s training interval.

\subsubsection{Results on WindWall-Quad}

Fig.~\ref{fig:windwall_long_horizon_rmse} presents the three-recording WindWall-Quad average. DA-PHNO-Transformer has mean position and velocity \mbox{RMSEs} of 0.0879~m and 0.2067~m/s across the ten evaluated horizons. DA-PHNO-TCN has slightly lower position errors up to 0.65~s and velocity errors up to 0.40~s; DA-PHNO-Transformer is lowest thereafter. At 1.50~s, DA-PHNO-Transformer reaches 0.2435~m and 0.4187~m/s, compared with 0.2550~m and 0.4547~m/s for DA-PHNO-TCN and 0.2715~m and 0.4449~m/s for DA-PHNO-MLP. The model of Rao et al. yields 0.3092~m and 0.5192~m/s, and PI-TCN yields 0.3695~m and 0.6164~m/s. These observations concern finite-horizon prediction; they do not establish stability for arbitrarily long rollouts.

PI-TCN shows a more pronounced increase in position and velocity errors as the prediction horizon extends. This error growth may partly reflect a mismatch between the nominal dynamics prior and the dynamics under wind, as prediction bias accumulates during open-loop rollout.

DA-PHNO learns the control-input map and disturbance generalized force directly from flight trajectories within the port-Hamiltonian structure. The model achieves lower long-horizon translational errors on both datasets without separately calibrating a nominal dynamics model or identifying its thrust and torque coefficients before prediction.

\section{Conclusion}
\label{sec:conclusion}

DA-PHNO augments port-Hamiltonian dynamics on $\SE(3)$ with a history-conditioned six-dimensional generalized force for open-loop quadrotor prediction under wind. This design models partially observed aerodynamic disturbances while preserving the backbone's geometric and energy-structured form.
Experiments on the public Neural-Fly benchmark and our self-collected WindWall-Quad flight dataset showed that disturbance-aware conditioning improves rollout prediction under held-out wind conditions. DA-PHNO-Transformer achieved consistent position and velocity improvements over Baseline, with larger relative reductions on Neural-Fly than on WindWall-Quad. However, attitude and angular-velocity errors remained higher than those of the best reference model in some wind conditions.

The current evaluation focuses on open-loop rollout prediction rather than closed-loop trajectory tracking or control. Future work will integrate the learned dynamics into receding-horizon control and evaluate its effect on closed-loop flight performance.

\ifCLASSOPTIONcaptionsoff
  \newpage
\fi



%
\bibliographystyle{IEEEtran}

\bibliography{ref_1}

@article{zhang2021rnmpc,
  author  = {Kunwu Zhang and Yang Shi and Huaiyuan Sheng},
  title   = {Robust Nonlinear Model Predictive Control Based Visual Servoing of Quadrotor {UAVs}},
  journal = {IEEE/ASME Transactions on Mechatronics},
  volume  = {26}, number = {2}, pages = {700--708}, year = {2021},
  doi     = {10.1109/TMECH.2021.3053267}
}

@article{li2023robocentric,
  author  = {Yihang Li and Guozheng Lu and Dongjiao He and Fu Zhang},
  title   = {Robocentric Model-Based Visual Servoing for Quadrotor Flights},
  journal = {IEEE/ASME Transactions on Mechatronics},
  volume  = {28}, number = {4}, pages = {2155--2166}, year = {2023},
  doi     = {10.1109/TMECH.2022.3231405}
}

@article{jeon2021wind,
  author  = {Heegyun Jeon and Jeyoung Song and Hanbit Lee and Yongsoon Eun},
  title   = {Modeling Quadrotor Dynamics in a Wind Field},
  journal = {IEEE/ASME Transactions on Mechatronics},
  volume  = {26}, number = {3}, pages = {1401--1411}, year = {2021},
  doi     = {10.1109/TMECH.2020.3019831}
}

@article{dantu2024adaptive,
  author  = {Swati Dantu and Rishabh Dev Yadav and Ananth Rachakonda and Spandan Roy and Simone Baldi},
  title   = {Adaptive Tracking and Anti-Swing Control of Quadrotors Carrying Suspended Payload Under State-Dependent Uncertainty},
  journal = {IEEE/ASME Transactions on Mechatronics},
  volume  = {30}, number = {6}, pages = {4568--4580}, year = {2025},
  doi     = {10.1109/TMECH.2024.3492957}
}

@article{oconnell2022neuralfly,
  author  = {Michael O'Connell and Guanya Shi and Xichen Shi and Kamyar Azizzadenesheli and Anima Anandkumar and Yisong Yue and Soon-Jo Chung},
  title   = {{Neural-Fly} Enables Rapid Learning for Agile Flight in Strong Winds},
  journal = {Science Robotics},
  volume  = {7}, number = {66}, pages = {eabm6597}, year = {2022},
  doi     = {10.1126/scirobotics.abm6597}
}

@inproceedings{bauersfeld2021neurobem,
  author    = {Leonard Bauersfeld and Elia Kaufmann and Philipp Foehn and Sihao Sun and Davide Scaramuzza},
  title     = {{NeuroBEM}: Hybrid Aerodynamic Quadrotor Model},
  booktitle = {Robotics: Science and Systems XVII},
  year      = {2021},
  doi       = {10.15607/RSS.2021.XVII.042}
}

@inproceedings{PIWAN11247234,
  author    = {Mengyun Wang and Bo Wang and Yifeng Niu and Chang Wang},
  title     = {{PI-WAN}: A Physics-Informed Wind-Adaptive Network for Quadrotor Dynamics Prediction in Unknown Environments},
  booktitle = {2025 IEEE/RSJ International Conference on Intelligent Robots and Systems (IROS)},
  pages     = {5413--5419}, year = {2025},
  doi       = {10.1109/IROS60139.2025.11247234}
}

@article{nguyen2011model,
  author  = {Duy Nguyen-Tuong and Jan Peters},
  title   = {Model Learning for Robot Control: A Survey},
  journal = {Cognitive Processing},
  volume  = {12}, number = {4}, pages = {319--340}, year = {2011},
  doi     = {10.1007/s10339-011-0404-1}
}

@inproceedings{pilco2011deisenroth,
  author    = {Marc Peter Deisenroth and Carl Edward Rasmussen},
  title     = {{PILCO}: A Model-Based and Data-Efficient Approach to Policy Search},
  booktitle = {Proceedings of the 28th International Conference on Machine Learning (ICML)},
  pages     = {465--472}, year = {2011}
}

@inproceedings{Williams2017informa,
  author    = {Grady Williams and Nolan Wagener and Brian Goldfain and Paul Drews and James M. Rehg and Byron Boots and Evangelos A. Theodorou},
  title     = {Information Theoretic {MPC} for Model-Based Reinforcement Learning},
  booktitle = {2017 IEEE International Conference on Robotics and Automation (ICRA)},
  pages     = {1714--1721}, year = {2017},
  doi       = {10.1109/ICRA.2017.7989202}
}

@inproceedings{Chua2018deeprl,
  author    = {Kurtland Chua and Roberto Calandra and Rowan McAllister and Sergey Levine},
  title     = {Deep Reinforcement Learning in a Handful of Trials Using Probabilistic Dynamics Models},
  booktitle = {Advances in Neural Information Processing Systems},
  volume    = {31}, pages = {4754--4765}, year = {2018}
}

@article{DeepDynamics10499707,
  author  = {John Chrosniak and Jingyun Ning and Madhur Behl},
  title   = {Deep Dynamics: Vehicle Dynamics Modeling With a Physics-Constrained Neural Network for Autonomous Racing},
  journal = {IEEE Robotics and Automation Letters},
  volume  = {9}, number = {6}, pages = {5292--5297}, year = {2024},
  doi     = {10.1109/LRA.2024.3388847}
}

@article{GU2024104569,
  author  = {Weibin Gu and Stefano Primatesta and Alessandro Rizzo},
  title   = {Physics-Informed Neural Network for Quadrotor Dynamical Modeling},
  journal = {Robotics and Autonomous Systems},
  volume  = {171}, pages = {104569}, year = {2024},
  doi     = {10.1016/j.robot.2023.104569}
}

@inproceedings{nerulander,
  author    = {Guanya Shi and Xichen Shi and Michael O'Connell and Rose Yu and Kamyar Azizzadenesheli and Anima Anandkumar and Yisong Yue and Soon-Jo Chung},
  title     = {Neural Lander: Stable Drone Landing Control Using Learned Dynamics},
  booktitle = {2019 International Conference on Robotics and Automation (ICRA)},
  pages     = {9784--9790}, year = {2019},
  doi       = {10.1109/ICRA.2019.8794351}
}

@article{datempc,
  author  = {Guillem Torrente and Elia Kaufmann and Philipp Foehn and Davide Scaramuzza},
  title   = {Data-Driven {MPC} for Quadrotors},
  journal = {IEEE Robotics and Automation Letters},
  volume  = {6}, number = {2}, pages = {3769--3776}, year = {2021},
  doi     = {10.1109/LRA.2021.3061307}
}

@article{cioffi2025hdvio2,
  author  = {Giovanni Cioffi and Leonard Bauersfeld and Davide Scaramuzza},
  title   = {{HDVIO2.0}: Wind and Disturbance Estimation With Hybrid Dynamics {VIO}},
  journal = {IEEE Transactions on Robotics},
  volume  = {41}, pages = {5396--5410}, year = {2025},
  doi     = {10.1109/TRO.2025.3603551}
}

@inproceedings{RAMPNet,
  author    = {Sourav Sanyal and Kaushik Roy},
  title     = {{RAMP-Net}: A Robust Adaptive {MPC} for Quadrotors via Physics-Informed Neural Network},
  booktitle = {2023 IEEE International Conference on Robotics and Automation (ICRA)},
  pages     = {1019--1025}, year = {2023},
  doi       = {10.1109/ICRA48891.2023.10161410}
}

@article{PITCN9834096,
  author  = {Alessandro Saviolo and Guanrui Li and Giuseppe Loianno},
  title   = {Physics-Inspired Temporal Learning of Quadrotor Dynamics for Accurate Model Predictive Trajectory Tracking},
  journal = {IEEE Robotics and Automation Letters},
  volume  = {7}, number = {4}, pages = {10256--10263}, year = {2022},
  doi     = {10.1109/LRA.2022.3192609}
}

@inproceedings{PlugandPlayPH,
  author    = {Kaiyuan Tan and Peilun Li and Jun Wang and Thomas Beckers},
  title     = {Plug-and-Play Physics-Informed Learning Using Uncertainty Quantified Port-Hamiltonian Models},
  booktitle = {2025 IEEE International Conference on Robotics and Automation (ICRA)},
  pages     = {10980--10986}, year = {2025},
  doi       = {10.1109/ICRA55743.2025.11127683}
}

@article{Lagran2025hu,
  author  = {Hongbo Hu and Zhikai Shen and Chungang Zhuang},
  title   = {A {PINN}-Based Friction-Inclusive Dynamics Modeling Method for Industrial Robots},
  journal = {IEEE Transactions on Industrial Electronics},
  volume  = {72}, number = {5}, pages = {5136--5144}, year = {2025},
  doi     = {10.1109/TIE.2024.3476977}
}

@article{LI2025102633,
  author  = {Zhiming Li and Shuangshuang Wu and Wenbai Chen and Fuchun Sun},
  title   = {Physics-Informed Neural Networks for Compliant Robotic Manipulators Dynamic Modeling},
  journal = {Journal of Computational Science},
  volume  = {90}, pages = {102633}, year = {2025},
  doi     = {10.1016/j.jocs.2025.102633}
}

@article{lutter2023combining_physics_deep_learning,
  author  = {Michael Lutter and Jan Peters},
  title   = {Combining Physics and Deep Learning to Learn Continuous-Time Dynamics Models},
  journal = {The International Journal of Robotics Research},
  volume  = {42}, number = {3}, pages = {83--107}, year = {2023},
  doi     = {10.1177/02783649231169492}
}

@inproceedings{lutter2019deep_lagrangian_networks,
  author    = {Michael Lutter and Christian Ritter and Jan Peters},
  title     = {Deep Lagrangian Networks: Using Physics as Model Prior for Deep Learning},
  booktitle = {International Conference on Learning Representations (ICLR)},
  year      = {2019}
}

@article{cranmer2020lagrangianneuralnetworks,
  author  = {Miles Cranmer and Sam Greydanus and Stephan Hoyer and Peter Battaglia and David Spergel and Shirley Ho},
  title   = {Lagrangian Neural Networks},
  journal = {arXiv preprint arXiv:2003.04630},
  year    = {2020}
}

@inproceedings{liu2022manipulator,
  author    = {Lu Liu and Guoyu Zuo and Jiangeng Li and Jianfeng Li},
  title     = {Dynamics Modeling With Realistic Constraints for Trajectory Tracking Control of Manipulator},
  booktitle = {2022 IEEE International Conference on Real-Time Computing and Robotics (RCAR)},
  pages     = {99--104}, year = {2022},
  doi       = {10.1109/RCAR54675.2022.9872303}
}

@inproceedings{breese2022physics,
  author    = {Bennett Breese and Manish Kumar and Michael Bolender and David W. Casbeer},
  title     = {Physics-Based Neural Networks for Modeling and Control of Aerial Vehicles},
  booktitle = {2022 American Control Conference (ACC)},
  pages     = {3218--3223}, year = {2022},
  doi       = {10.23919/ACC53348.2022.9867338}
}

@article{liang2025dynamics,
  author  = {Xianglong Liang and Tianyu Gao and Zhikai Yao and Jianyong Yao},
  title   = {Dynamics Modeling of Robot Manipulators Based on Deep Lagrangian Network and Torque Separation Technique},
  journal = {International Journal of Mechanical System Dynamics},
  volume  = {6}, number = {1}, pages = {50--64}, year = {2026},
  doi     = {10.1002/msd2.70048}
}

@article{li2026Learning,
  author  = {Zhiming Li and Fengyu Sun and Shuangshuang Wu and Fuchun Sun and Peilin Xiong and Cong Liu and Wenbai Chen},
  title   = {Learning Accurate Robot Dynamics From Position-Only Data With Discrete Lagrangian Neural Networks},
  journal = {IEEE Robotics and Automation Letters},
  volume  = {11}, number = {3}, pages = {2927--2934}, year = {2026},
  doi     = {10.1109/LRA.2026.3655271}
}

@inproceedings{greydanus2019hamiltonian,
  author    = {Sam Greydanus and Misko Dzamba and Jason Yosinski},
  title     = {Hamiltonian Neural Networks},
  booktitle = {Advances in Neural Information Processing Systems},
  volume    = {32}, pages = {15353--15363}, year = {2019}
}

@inproceedings{chen2020symplecticrecurrentneuralnetworks,
  author    = {Zhengdao Chen and Jianyu Zhang and Martin Arjovsky and L{\'e}on Bottou},
  title     = {Symplectic Recurrent Neural Networks},
  booktitle = {International Conference on Learning Representations (ICLR)},
  year      = {2020}
}

@inproceedings{neary2023compositional,
  author    = {Cyrus Neary and Ufuk Topcu},
  title     = {Compositional Learning of Dynamical System Models Using Port-Hamiltonian Neural Networks},
  booktitle = {Proceedings of the 5th Annual Learning for Dynamics and Control Conference},
  series    = {Proceedings of Machine Learning Research},
  volume    = {211}, pages = {679--691}, year = {2023}
}

@article{bertalan2019learning,
  author  = {Tom Bertalan and Felix Dietrich and Igor Mezi{\'c} and Ioannis G. Kevrekidis},
  title   = {On Learning Hamiltonian Systems From Data},
  journal = {Chaos: An Interdisciplinary Journal of Nonlinear Science},
  volume  = {29}, number = {12}, pages = {121107}, year = {2019},
  doi     = {10.1063/1.5128231}
}

@inproceedings{finzi2020simplifying,
  author    = {Marc Finzi and Ke Alexander Wang and Andrew Gordon Wilson},
  title     = {Simplifying Hamiltonian and Lagrangian Neural Networks via Explicit Constraints},
  booktitle = {Advances in Neural Information Processing Systems},
  volume    = {33}, pages = {13880--13889}, year = {2020}
}

@inproceedings{zhong2019symplectic,
  author    = {Yaofeng Desmond Zhong and Biswadip Dey and Amit Chakraborty},
  title     = {Symplectic {ODE-Net}: Learning Hamiltonian Dynamics With Control},
  booktitle = {International Conference on Learning Representations (ICLR)},
  year      = {2020}
}

@article{willard2022integrating,
  author  = {Jared Willard and Xiaowei Jia and Shaoming Xu and Michael Steinbach and Vipin Kumar},
  title   = {Integrating Scientific Knowledge With Machine Learning for Engineering and Environmental Systems},
  journal = {ACM Computing Surveys},
  volume  = {55}, number = {4}, pages = {1--37}, year = {2023},
  doi     = {10.1145/3514228}
}

@article{ayala2023energyph,
  author  = {Edgar Perez Ayala and Yongxin Wu and Kanty Rabenorosoa and Le Gorrec, Yann},
  title   = {Energy-Based Modeling and Control of a Piezotube Actuated Optical Fiber},
  journal = {IEEE/ASME Transactions on Mechatronics},
  volume  = {28}, number = {1}, pages = {385--395}, year = {2023},
  doi     = {10.1109/TMECH.2022.3199566}
}

@inproceedings{zhong2020dissipative,
  author    = {Yaofeng Desmond Zhong and Biswadip Dey and Amit Chakraborty},
  title     = {Dissipative {SymODEN}: Encoding Hamiltonian Dynamics With Dissipation and Control Into Deep Learning},
  booktitle = {ICLR Workshop on Integration of Deep Neural Models and Differential Equations},
  year      = {2020}
}

@article{yannik2024liegroups,
  author  = {Yannik P. Wotte and Federico Califano and Stefano Stramigioli},
  title   = {Optimal Potential Shaping on {SE}(3) via Neural Ordinary Differential Equations on Lie Groups},
  journal = {The International Journal of Robotics Research},
  volume  = {43}, number = {14}, pages = {2221--2244}, year = {2024},
  doi     = {10.1177/02783649241256044}
}

@article{duong2024porthamiltonian,
  author  = {Thai Duong and Abdullah Altawaitan and Jason Stanley and Nikolay Atanasov},
  title   = {Port-Hamiltonian Neural {ODE} Networks on Lie Groups for Robot Dynamics Learning and Control},
  journal = {IEEE Transactions on Robotics},
  volume  = {40}, pages = {3695--3715}, year = {2024},
  doi     = {10.1109/TRO.2024.3428433}
}

@article{wang2025symplectic,
  author  = {Fei Wang and Liping Chen and Jianwan Ding},
  title   = {Symplectic Physics-Embedded Learning via Lie Groups Hamiltonian Formulation for Serial Manipulator Dynamics Prediction},
  journal = {Scientific Reports},
  volume  = {15}, number = {1}, pages = {33179}, year = {2025},
  doi     = {10.1038/s41598-025-17935-w}
}

@inproceedings{NIPS2017transformer,
  author    = {Ashish Vaswani and Noam Shazeer and Niki Parmar and Jakob Uszkoreit and Llion Jones and Aidan N. Gomez and Lukasz Kaiser and Illia Polosukhin},
  title     = {Attention Is All You Need},
  booktitle = {Advances in Neural Information Processing Systems},
  volume    = {30}, pages = {5998--6008}, year = {2017}
}

@article{jia2024evolver,
  author = {Jindou Jia and Wenyu Zhang and Kexin Guo and Jianliang Wang and Xiang Yu and Yang Shi and Lei Guo},
  title = {{EVOLVER}: Online Learning and Prediction of Disturbances for Robot Control},
  journal = {IEEE Transactions on Robotics},
  year = {2024},
  volume = {40},
  pages = {382--402},
  doi = {10.1109/TRO.2023.3326318}
}

@inproceedings{jia2025feedback,
  author = {Jindou Jia and Zihan Yang and Meng Wang and Kexin Guo and Jianfei Yang and Xiang Yu and Lei Guo},
  title = {Feedback Favors the Generalization of Neural {ODEs}},
  booktitle = {The Thirteenth International Conference on Learning Representations},
  year = {2025},
  url = {https://openreview.net/forum?id=cmfyMV45XO}
}

@inproceedings{rao2024longhorizon,
  author = {Pratyaksh Prabhav Rao and Alessandro Saviolo and Tommaso Castiglione Ferrari and Giuseppe Loianno},
  title = {Learning Long-Horizon Predictions for Quadrotor Dynamics},
  booktitle = {2024 IEEE/RSJ International Conference on Intelligent Robots and Systems (IROS)},
  year = {2024},
  pages = {12758--12765},
  doi = {10.1109/IROS58592.2024.10801793}
}

@article{jia2026physicsfiltering,
  author = {Jindou Jia and Shixuan Han and Meng Wang and Gen Li and Zihan Yang and Sicheng Zhou and Kexin Guo and Jianfei Yang and Xiang Yu and Wei Wang and Lei Guo},
  title = {Physics filtering favors the generalization of robot learning},
  journal = {npj Robotics},
  year = {2026},
  volume = {4},
  pages = {48},
  doi = {10.1038/s44182-026-00114-y}
}
\begin{IEEEbiography}[{\includegraphics[width=1in,height=1.25in,clip,keepaspectratio]{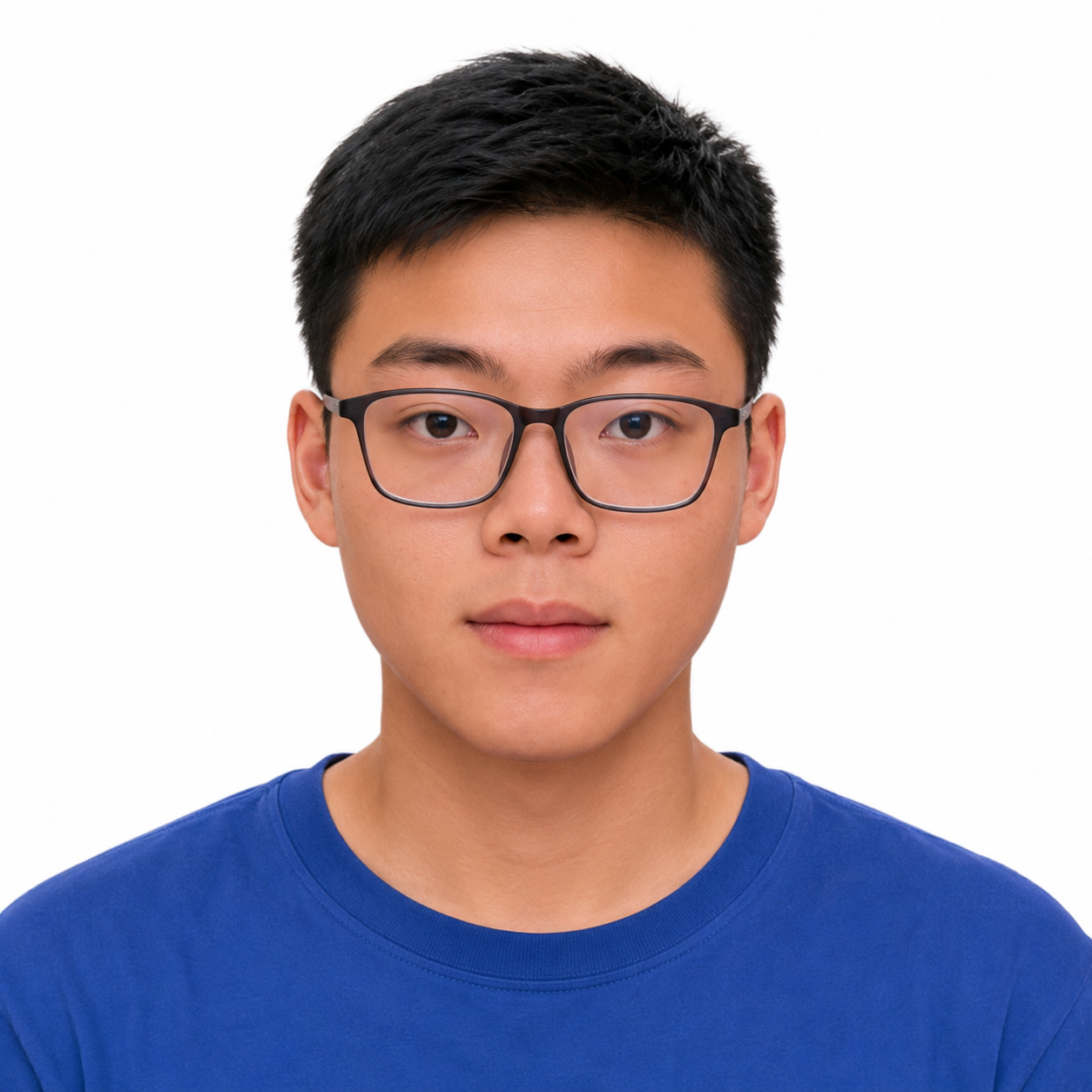}}]{Jiyuan Zheng}
 was born in Chengdu, China, in 2000. He received the B.S. degree in Robotics Engineering from the School of Mechatronic Engineering, Beijing Information Science and Technology University, Beijing, China, in 2022, and the M.E. degree in Armament Science and Technology from the School of Mechatronical Engineering, Beijing Institute of Technology, Beijing, China, in 2025. He is currently pursuing the Ph.D. degree in Electronic Information with the School of Automation Science and Electrical Engineering, Beihang University, Beijing, China.

His current research interests include dynamics modeling, dynamics-aided integrated navigation, visual navigation and multi-sensor information fusion for autonomous aerial systems.
\end{IEEEbiography}
\begin{IEEEbiography}[{\includegraphics[width=1in,height=1.25in,clip,keepaspectratio]{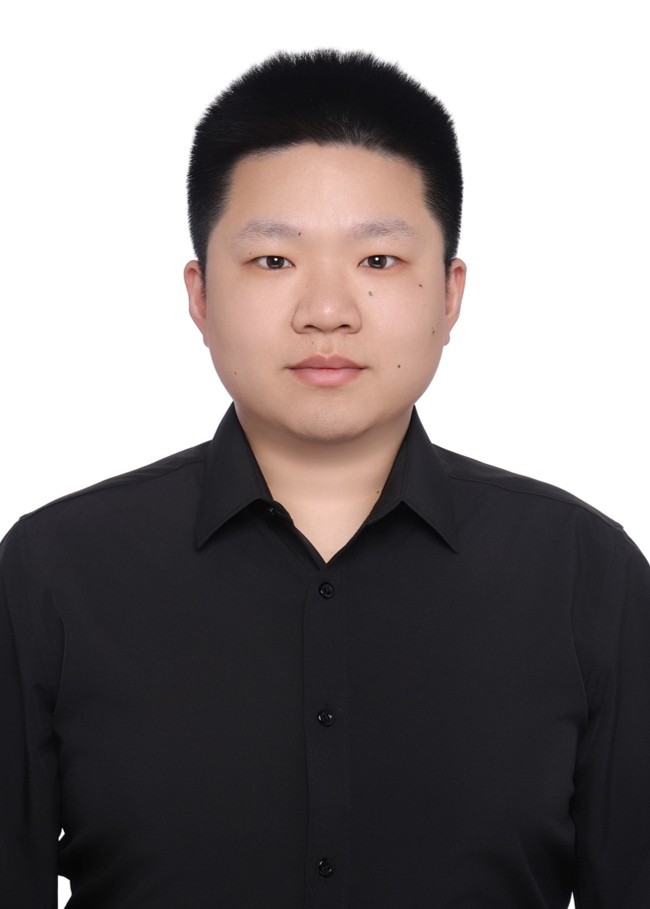}}]{Teng Zhang} 
was born in Weifang, Shandong, China, in 1995. He received the B.S. degree in automation from Qingdao University, Qingdao, China, in 2018. He received the M.S. degree in control engineering from the School of Automation Science and Electrical Engineering, Beihang University, Beijing, China, in 2021, and the Ph.D. degree in control science and engineering from the same school in 2026. 

He is currently an Assistant Researcher with the School of Automation Science and Electrical Engineering, Beihang University. His research interests include bio-inspired intelligent navigation and its applications to unmanned systems.

\end{IEEEbiography}
\begin{IEEEbiography}[{\includegraphics[width=1in,height=1.25in,clip,keepaspectratio]{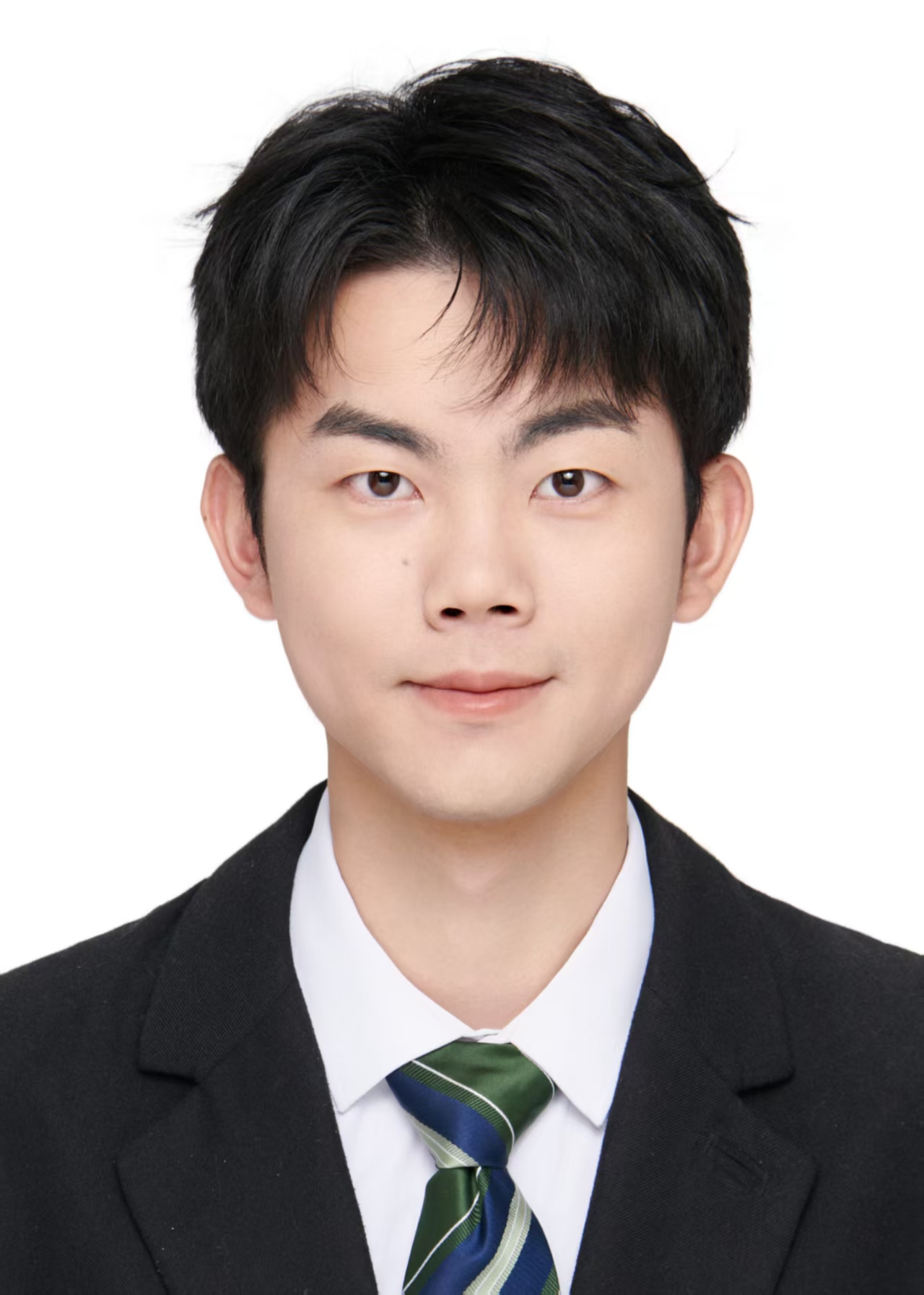}}]{Hefeng Zheng}
was born in Quanzhou, China, in 2003. He received the B.S. degree in Automation from the School of Information Science and Electrical Engineering, Harbin Institute of Technology (Weihai), Weihai, China, in 2025. He is currently pursuing the M.E. degree in Control Engineering with the School of Automation Science and Electrical Engineering, Beihang University, Beijing, China.

His current research interests include visual navigation, polarization navigation, and multi-sensor information fusion for autonomous aerial systems.
\end{IEEEbiography}
\begin{IEEEbiography}[{\includegraphics[width=1in,height=1.25in,clip,keepaspectratio]{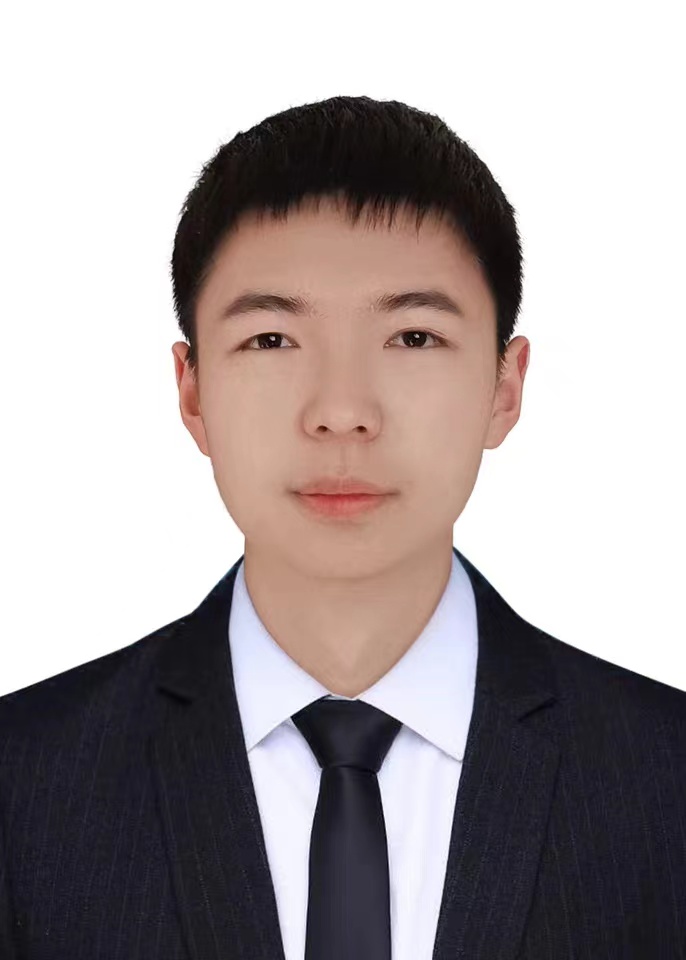}}]{Hao Wang }
was born in Sichuan, China. He received the B.E. degree in Aircraft Design and Engineering from the School of Aeronautics, Northwestern Polytechnical University, Xi’an, China. He is currently pursuing the master’s degree in Unmanned Systems Science and Technology with the Institute of Unmanned Systems, Beihang University, Beijing, China. 

His current research interests include vision-and-language navigation for unmanned aerial vehicles, cooperative control of UAV swarms, and multi-UAV autonomous systems.
\end{IEEEbiography}

\vfill
\begin{IEEEbiography}[{\includegraphics[width=1in,height=1.25in,clip,keepaspectratio]{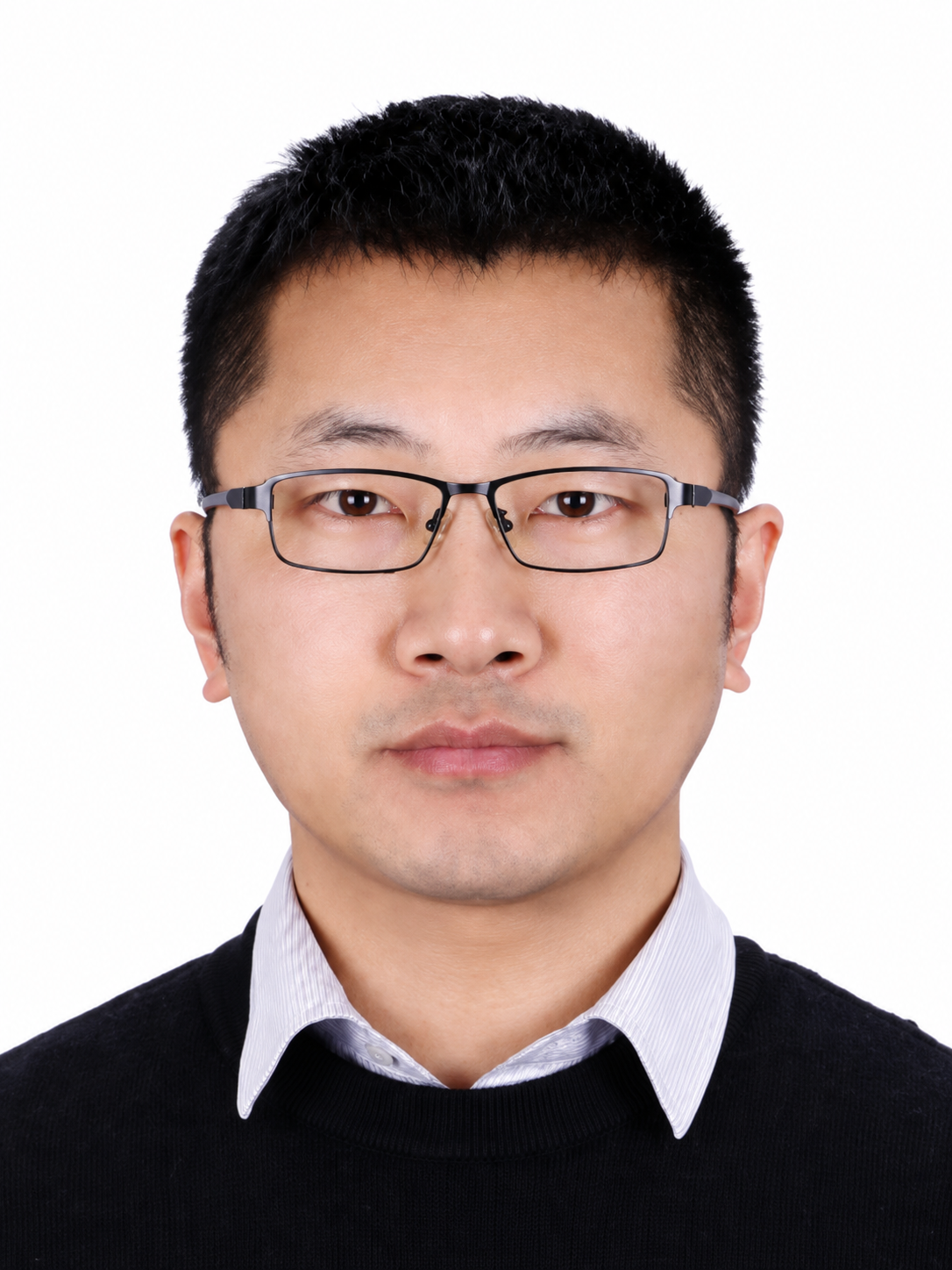}}]{Jian Yang}
was born in Chifeng, China, in 1987. He received the B.S. degree in control theory and control engineering from the Department of Automatic Control, Northeastern University, Shenyang, China, in 2011, and the Ph.D. degree in precision instrument and machinery from Beihang University, Beijing, China, in 2018.

Currently, he is a Professor with the School of Automation Science and Electrical Engineering, Beihang University. His research interests include bionic polarization navigation, autonomous navigation systems, and filter design with their applications to unmanned systems.

Dr. Yang was the recipient of the first prize of Technological Invention of China Instrument Society, in 2020 and Technological Invention of the Ministry of Education, in 2022, and the Youth Science and Technology Award of China Instrument Society, in 2024.
\end{IEEEbiography}

\vfill
\end{document}